\documentclass[sigconf,nonacm,pbalance]{acmart}

\usepackage{amsthm}
\usepackage{algorithm}
\usepackage{algpseudocode}
\usepackage{array}
\usepackage{multirow}
\usepackage{colortbl}
\usepackage{pgfplots}
\pgfplotsset{compat=1.18}
\usetikzlibrary{arrows.meta}  

\newtheorem{theorem}{Theorem}[section]
\newtheorem{lemma}[theorem]{Lemma}
\newtheorem{proposition}[theorem]{Proposition}
\newtheorem{corollary}[theorem]{Corollary}

\theoremstyle{remark}

\newtheorem{convention}[theorem]{Convention}

\newcommand{\epocrepo}{github.com/SamirMoustafa/EPOC/tree/paper-kdd27}
\newcommand{\epocrepotext}{\underline{github.com/}\allowbreak
  \underline{SamirMoustafa/}\allowbreak\underline{EPOC/}\allowbreak
  \underline{tree/paper-kdd27}}

\definecolor{rtMBPDC}{HTML}{009E73}   
\definecolor{rtOnline}{HTML}{0072B2}  
\definecolor{rtEPOC}{HTML}{D55E00}    
\definecolor{rtGEMMEPOC}{HTML}{CC79A7}  
\definecolor{rtMBKM}{HTML}{F79646}
\definecolor{rtPDC}{HTML}{4BACC6}
\definecolor{rtKM}{HTML}{7F4F24}
\definecolor{rtDP}{HTML}{A5A5A5}
\definecolor{rtDCP}{HTML}{C3D69B}
\definecolor{rtPDP}{HTML}{FFC000}
\definecolor{rtDACE}{HTML}{DB2C8E}
\definecolor{rtDACPDC}{HTML}{548235}

\def\barlabelfont{\bfseries\fontsize{4}{4}\selectfont}
\newcommand{\rtbarplot}[2]{%
  \addplot+[
    ybar,
    fill={#1},
    draw=black,
    mark=none,
    point meta=explicit symbolic,
    nodes near coords={%
      \pgfmathparse{\pgfplotspointmeta}%
      \pgfmathprintnumber[fixed, precision=1, 1000 sep={,}]{\pgfmathresult}%
    },
    every node near coord/.append style={%
      font=\barlabelfont,
      text=black,
      rotate=90,
      anchor=west,
      draw=black,
      fill=white,
      rounded corners=1.5pt,
      inner sep=1pt,
      line width=0.25pt,
      xshift=2pt,
    },
  ] coordinates {#2};%
}

\pgfplotsset{
  rtchart axis/.style={
    width=\linewidth,
    height=3.0cm,
    major x tick style=transparent,
    ybar,
    /pgf/bar width=2pt,
    ymajorgrids=true,
    yminorgrids=true,
    major grid style={gray!60, thin},
    yminorticks=true,
    minor y tick num=2,
    minor y tick style={draw=none},
    minor grid style={gray!5, thin},
    log ticks with fixed point,
    log basis y=10,
    /pgf/number format/.cd,
      fixed,
      precision=0,
      1000 sep={,},
    symbolic x coords={2,16,64,256,1024,2048},
    xtick=data,
    log origin=infty,
    enlarge x limits=0.12,
    enlarge y limits={upper, value=0.35},
    clip=false,
  },
  rtchart hidex/.style={rtchart axis, xticklabels={}, yticklabel style={font=\scriptsize, anchor=east}},
  rtchart showx/.style={rtchart axis, xlabel={Feature dimension $d$}, yticklabel style={font=\scriptsize, anchor=east}},
}

\newcommand{\rtylabel}{\rotatebox{90}{Runtime (ms)}}

\newcommand{\rtN}[1]{$\vcenter{\hbox{\rotatebox{90}{$N{=}10^{#1}$}}}$}

\newcommand{\rtchart}[4]{%
  \begin{tikzpicture}[baseline=(current bounding box.center)]
    \begin{axis}[rtchart hidex, ymode=log]
      \rtbarplot{rtMBPDC}{#1}%
      \rtbarplot{rtOnline}{#2}%
      \rtbarplot{rtEPOC}{#3}%
      \rtbarplot{rtGEMMEPOC}{#4}%
    \end{axis}
  \end{tikzpicture}%
}

\newcommand{\rtchartbottom}[4]{%
  \begin{tikzpicture}[baseline=(current bounding box.center)]
    \begin{axis}[rtchart showx, ymode=log]
      \rtbarplot{rtMBPDC}{#1}%
      \rtbarplot{rtOnline}{#2}%
      \rtbarplot{rtEPOC}{#3}%
      \rtbarplot{rtGEMMEPOC}{#4}%
    \end{axis}
  \end{tikzpicture}%
}

\newcommand{\rtkey}[2]{%
  \tikz[baseline=-0.5ex]{\draw[fill=#1,draw=black] (0,0) rectangle (1.6ex,1.6ex);}%
  \,#2%
}

\newcommand{\rtlegend}{%
  \scriptsize
  \begin{tabular}{@{}l@{\hspace{1.5em}}l@{}}
    \rtkey{rtMBPDC}{MiniBatch PDC-DP-Means~\cite{dinari2022revisiting}} &
    \rtkey{rtOnline}{\textsc{Online}~\cite{macqueen1967some,kulis2012revisiting,dinari2022revisiting}} \\
    \rtkey{rtEPOC}{EPOC (ours)} &
    \rtkey{rtGEMMEPOC}{GEMM-EPOC (ours)} \\
  \end{tabular}%
}

\newcommand{\dsrtbarplot}[2]{%
  \addplot+[
    ybar,
    fill={#1},
    draw=black,
    mark=none,
    point meta=explicit symbolic,
    nodes near coords={%
      \edef\currmeta{\pgfplotspointmeta}%
      \def\toname{t/o}%
      \ifx\currmeta\toname
        t/o%
      \else
        \pgfmathprintnumber[fixed, precision=0, 1000 sep={,}]{\currmeta}%
      \fi
    },
    every node near coord/.append style={%
      font=\barlabelfont,
      text=black,
      rotate=90,
      anchor=west,
      draw=black,
      fill=white,
      rounded corners=1.5pt,
      inner sep=0.5pt,
      line width=0.2pt,
      xshift=2pt,
    },
  ] coordinates {#2};%
}

\newcommand{\dsrtmaxcompleted}{280000}

\pgfplotsset{
  dsrtchart axis/.style={
    width=\textwidth,
    height=4.2cm,
    major x tick style=transparent,
    ybar,
    /pgf/bar width=1.8pt,
    ymajorgrids=true,
    yminorgrids=true,
    major grid style={gray!60, thin},
    yminorticks=true,
    minor y tick num=2,
    minor y tick style={draw=none},
    minor grid style={gray!5, thin},
    log ticks with fixed point,
    log basis y=10,
    /pgf/number format/.cd,
      fixed,
      precision=0,
      1000 sep={,},
    symbolic x coords={G2D,G10D,MNIST,FMNIST,INFMNIST,IN100,IN1K,Cover,KDD},
    xtick=data,
    xticklabels={
      {\shortstack{2D Gaussian\\$N{=}901{,}600$\\$d{=}2$}},
      {\shortstack{10D Gaussian\\$N{=}90{,}160$\\$d{=}10$}},
      {\shortstack{MNIST\\$N{=}54{,}096$\\$d{=}16$}},
      {\shortstack{Fashion-MNIST\\$N{=}63{,}112$\\$d{=}16$}},
      {\shortstack{INFMNIST\\$N{=}360{,}640$\\$d{=}784$}},
      {\shortstack{ImageNet100\\$N{=}114{,}221$\\$d{=}64$}},
      {\shortstack{ImageNet1K\\$N{=}1{,}155{,}099$\\$d{=}128$}},
      {\shortstack{CoverType\\$N{=}523{,}840$\\$d{=}54$}},
      {\shortstack{KDDCup99\\$N{=}445{,}409$\\$d{=}118$}}},
    xticklabel style={font=\scriptsize, align=center},
    yticklabel style={font=\scriptsize, anchor=east},
    xlabel={},
    ylabel={Runtime (ms)},
    log origin=infty,
    ymax=\dsrtmaxcompleted,
    enlarge x limits=0.06,
    enlarge y limits=false,
    clip=false,
  },
}

\newcommand{\ra}[1]{\renewcommand{\arraystretch}{#1}}
\newcommand{\rowgrouplabel}[2]{\multirow{#1}{*}{\rotatebox{90}{#2}}}
\newcommand{\minibatchgrouplabel}{%
  \rowgrouplabel{3}{\textbf{\begin{tabular}{@{}c@{}}Mini-\\batch\end{tabular}}}%
}

\newlength{\tabdatasetwidth}
\newlength{\tabheaderheight}
\newlength{\tabmethodwidth}
\newcolumntype{M}{>{\raggedright\arraybackslash}p{\tabmethodwidth}}
\newcolumntype{D}{>{\centering\arraybackslash}p{\tabdatasetwidth}}

\newcommand{\tabmethod}[1]{%
  \begin{minipage}[t]{\tabmethodwidth}%
    \raggedright\footnotesize\protect #1%
  \end{minipage}%
}

\newcommand{\tabdataset}[1]{%
  \begin{minipage}[c][\tabheaderheight][c]{\tabdatasetwidth}%
    \centering
    \rotatebox{45}{\parbox{\tabheaderheight}{\centering\footnotesize #1}}%
  \end{minipage}%
}
\newcommand{\tabmethodheader}{%
  \begin{minipage}[c][\tabheaderheight][c]{\tabmethodwidth}%
    \centering\textbf{Method / dataset}%
  \end{minipage}%
}
\newcommand{\tbd}{---}
\def\stdscale{1.1}%
\newcommand{\nmistat}[2]{$#1_{\text{\scalebox{\stdscale}{$\scriptscriptstyle\pm\,#2$}}}$}
\newcommand{\nmistatbf}[2]{$\mathbf{#1}_{\text{\scalebox{\stdscale}{$\scriptscriptstyle\pm\,#2$}}}$}
\newcommand{\nmistatgray}[2]{%
  \begingroup
  \setlength{\fboxsep}{0.5pt}%
  \colorbox{gray!25}{\nmistat{#1}{#2}}%
  \endgroup
}
\newcommand{\nmistatbfgray}[2]{%
  \begingroup
  \setlength{\fboxsep}{0.5pt}%
  \colorbox{gray!25}{\nmistatbf{#1}{#2}}%
  \endgroup
}

\AtBeginDocument{%
  }

\begin{document}


\title{EPOC: Exact Parallel Online Clustering}

\author{Samir Moustafa}
\orcid{0000-0002-0674-9667}
\affiliation{%
  \institution{CeMM Research Center for Molecular Medicine\\ of the Austrian Academy of Sciences}
  \city{Vienna}
  \country{Austria}}
\affiliation{%
  \department{Faculty of Computer Science}
  \institution{University of Vienna}
  \city{Vienna}
  \country{Austria}}
\email{samir.moustafa@univie.ac.at}

\renewcommand{\shortauthors}{Samir Moustafa}

\begin{abstract}
  Clustering with an unknown number of clusters often assigns points
  sequentially so that each update affects later assignments.  This
  ordered processing defines a specific clustering trajectory, but it
  also forces points in a batch to wait for their predecessors, so
  assignments cannot be computed independently in parallel.
  We study how to accelerate that labeling step while preserving the
  sequential reference trajectory.  Given fixed labels, centroid updates
  reduce to order-invariant sufficient statistics, so the principal
  order-dependent bottleneck is the labeling phase.  We resolve it with
  Exact Parallel Online Clustering (EPOC).  EPOC first assigns all
  points in parallel against a frozen snapshot, then reconstructs the
  prefix states those labels would induce.  It verifies each assignment
  against its reconstructed state and repairs the earliest mismatch.
  A harmonic drift analysis shows that each centroid's
  movement decays with its assignment count, licensing a per-point margin certificate
  that prunes verification to points near decision boundaries and
  reduces per-batch work to a single parallel distance pass.
  EPOC carries a prescribed-trajectory guarantee.  Its replay-exact
  variant reproduces the sequential reference bit for bit under a fixed
  floating-point configuration, and a
  general matrix-matrix multiplication (GEMM) variant
  (GEMM-EPOC) is the throughput-oriented alternative with
  verified-label semantics under explicit floating-point bounds.
  Across nine benchmark datasets, EPOC exactly matches the sequential
  reference's clustering quality.  On synthetic moderate-to-high
  dimensional workloads, EPOC and GEMM-EPOC average $3.7{\times}$ and
  $3.4{\times}$ speedup over the sequential reference. At low dimensions,
  fixed overheads dominate.
  Among single-pass methods, EPOC matches or exceeds the
  mini-batch baseline on seven of nine datasets and the
  multi-pass baselines on three of nine.
\end{abstract}




\maketitle

\par\bigskip\noindent
{\small\itshape Author's preprint, accepted at the 33rd ACM SIGKDD Conference
  on Knowledge Discovery and Data Mining (KDD~'27).  Version of Record:
  \href{https://doi.org/10.1145/3862868.3871120}{doi:10.1145/\allowbreak 3862868.3871120}.}

\section{Introduction}

Many clustering pipelines receive data in batches and must learn the
number of clusters~$K$ as they go.  A
sequential reference, \textsc{Online}, assigns each point of a batch to
its nearest centroid and updates that centroid before the next point.
After each batch it may open one new cluster, using a
threshold~$\lambda$.  Each assignment thus depends on all earlier ones,
which resists parallel execution. 
Classical $k$-means fixes $K$ in
advance~\cite{lloyd1982least,macqueen1967some}, while repeated model
selection adds substantial cost~\cite{bachem2015coresets}.  Dirichlet
process means (DP-Means) instead opens a centroid when a point lies
farther than a threshold $\lambda$ from every existing
centroid~\cite{kulis2012revisiting}.
Related streaming models also grow $K$ as data arrive
~\cite{campbell2013dynamic,dinari2022sampling,casado2022dirichlet}.
Delayed Cluster DP-Means and its parallel and mini-batch variants
(PDC-DP-Means and MiniBatch PDC-DP-Means) delay cluster creation to enable
parallelism~\cite{dinari2022revisiting}.

For fixed-$K$ clustering, mini-batch processing and parallel distance
evaluation are natural accelerations
~\cite{sculley2010web,baligodugula2025efficient,kwedlo2019hybrid}.
They label a whole batch against a frozen snapshot (centroids held
fixed during the batch).  Under MacQueen's update~\cite{macqueen1967some},
each point is labeled against centroids already updated by its
predecessors.  Snapshot labels, centroids, and later creation
decisions can differ from the in-order pass.  Optimistic concurrency control for parallel
DP-Means~\cite{pan2013optimistic} restores equivalence to some serial
execution order when conflicts arise.  Related parallel or
speculative methods~\cite{chang2013parallel,jiang2017dace,feng2012speculative,igescu2023improving}
do not recover one prescribed left-to-right clustering order.
The unresolved problem is not distance parallelism, but
preserving order-dependent decisions while computing them in parallel.

\textsc{Online}
combines MacQueen's update~\cite{macqueen1967some}, the DP-Means
threshold~\cite{kulis2012revisiting}, and delayed
creation~\cite{dinari2022revisiting}.  MacQueen is our
left-to-right schedule within each batch and, given fixed labels,
admits an exact order-invariant reduction to sufficient statistics
(per-cluster sums and counts)~\cite{macqueen1967some,bottou1994convergence}.
Delayed creation decouples $K$ growth from within-batch labeling,
making speculate-verify-repair possible: assign against frozen
centroids, verify against reconstructed state, repair the earliest
mismatch.  Deviations from this prescribed trajectory are measurable
by exact match rather than by approximate agreement with an unspecified
serial schedule.
Exactness matters when results must not change with the implementation.
A stream pipeline whose alerts consume cluster IDs can switch from
\textsc{Online} to EPOC without revalidating anything downstream.  A
parallel implementation can be regression-tested against the serial one
by exact comparison.  Equal NMI gives neither property, because it does
not imply equal labels (Section~\ref{sec:quality-runtime}).
Exact trajectory match is not a claim that \textsc{Online}
maximizes clustering quality. We evaluate agreement with ground
truth.
The problem is to parallelize the order-dependent labels
while preserving that reference.

\begin{figure}[t]
  \centering
\definecolor{exOne}{HTML}{0072B2}   
\definecolor{exTwo}{HTML}{E69F00}   
\definecolor{exFix}{HTML}{D55E00}   
\definecolor{exOk}{HTML}{009E73}    
\definecolor{exGrey}{HTML}{8C8C8C}
\def\exsz{\fontsize{7}{8.4}\selectfont}
\def\exxs{\fontsize{6}{7.2}\selectfont}
\def\exbadgesz{\fontsize{5}{6}\selectfont}
\tikzset{
  ex pt/.style={circle, inner sep=0pt, minimum size=5pt},
  ex cn/.style={rectangle, inner sep=0pt, minimum size=5.8pt, line width=0.5pt},
  ex cnA/.style={ex cn, fill=exOne, draw=exOne!65!black},
  ex cnB/.style={ex cn, fill=exTwo, draw=exTwo!65!black},
  ex prev/.style={ex cn, fill=white, draw=#1!60, line width=0.6pt,
                  dash pattern=on 1.3pt off 0.9pt},
  ex move/.style={#1, line width=0.8pt, -{Stealth[length=3.2pt, width=2.8pt]},
                  shorten <=3.6pt, shorten >=3.6pt},
  ex axis/.style={black!38, line width=0.45pt},
  ex ring/.style={exFix, line width=0.75pt},
  ex bnd/.style={#1, line width=0.9pt, dash pattern=on 2pt off 1.3pt},
  ex badge/.style={circle, fill=black!72, text=white, font=\exbadgesz\bfseries,
                   inner sep=0pt, minimum size=7.4pt},
  ex title/.style={anchor=base west, font=\exsz\bfseries, inner sep=0pt},
  ex sub/.style={anchor=base west, font=\exsz, text=black!58, inner sep=0pt},
  ex lab/.style={inner sep=0pt, font=\exsz},
  ex ok/.pic={\draw[exOk, line width=0.85pt, line cap=round, line join=round]
                (-1.8pt,0.2pt) -- (-0.5pt,-1.2pt) -- (1.9pt,1.7pt);},
  ex no/.pic={\draw[exFix, line width=0.85pt, line cap=round]
                (-1.5pt,-1.5pt) -- (1.5pt,1.5pt) (-1.5pt,1.5pt) -- (1.5pt,-1.5pt);},
}
\begin{tikzpicture}[x=32.2pt, y=1pt]
  \def\exL{-2.689}   
  \def\exR{4.8}
  \def\exO{106}\def\exA{70}\def\exB{45}\def\exC{20}
  \path[use as bounding box] (\exL,0) rectangle ++(241.14749pt, 120pt);

  \foreach \g in {0,0.2,...,4.61} \draw[black!8, line width=0.25pt] (\g,10) -- (\g,111);
  \foreach \g in {0,1,2,3,4} {
    \draw[black!20, line width=0.35pt] (\g,10) -- (\g,111);
    \node[ex lab, text=black!55, anchor=north] at (\g,9.2) {\g};
  }
  \foreach \y in {\exO,\exA,\exB,\exC} \draw[ex axis] (-0.2,\y) -- (\exR,\y);

  \node[ex title] at (\exL,\exO+1) {(a)};
  \node[ex title] at (\exL+0.32,\exO+1)
       {\textsc{Online}\,{\exxs\mdseries\cite{macqueen1967some,kulis2012revisiting,dinari2022revisiting}}};
  \node[ex sub]   at (\exL+0.32,\exO-7.5) {one point at a time};
  \node[ex prev=exOne] at (0,\exO) {};
  \node[ex prev=exOne] at (0.8,\exO) {};
  \node[ex prev=exTwo] at (4,\exO) {};
  \draw[ex move=exOne] (0,\exO) -- (0.8,\exO);
  \draw[ex move=exOne] (0.8,\exO) -- (1.2667,\exO);
  \draw[ex move=exTwo, shorten <=2.9pt, shorten >=2.9pt] (4,\exO) -- (4.3,\exO);
  \node[ex cnA] at (1.2667,\exO) {};
  \node[ex cnB] at (4.3,\exO) {};
  \node[ex pt, fill=exOne] at (1.6,\exO) {};
  \node[ex pt, fill=exOne] at (2.2,\exO) {};
  \node[ex pt, fill=exTwo] at (4.6,\exO) {};
  \node[ex lab, anchor=south, fill=white, inner sep=0.6pt] at (1.6,\exO+4.2) {$x_1$};
  \node[ex lab, anchor=south, fill=white, inner sep=0.6pt] at (2.2,\exO+4.2) {$x_2$};
  \node[ex lab, anchor=south, fill=white, inner sep=0.6pt] at (4.6,\exO+4.2) {$x_3$};

  \draw[black!30, line width=0.4pt] (\exL,94.5) -- (\exR,94.5);
  \node[anchor=base west, font=\exsz, fill=white, inner xsep=0pt,
        inner ysep=1pt] at (\exL+0.32,85)
       {\textbf{EPOC}\enspace\textcolor{black!58}{each step runs in parallel}};
  \node[ex title] at (\exL,85) {(b)};

  \node[ex badge] at (\exL+0.115,\exA+2.6) {1};
  \node[ex title] at (\exL+0.32,\exA+1) {Speculate};
  \node[ex sub]   at (\exL+0.32,\exA-7.5) {frozen centroids};
  \draw[ex bnd=black!60] (2,\exA-9) -- (2,\exA+9);
  \node[ex cnA] at (0,\exA) {};
  \node[ex cnB] at (4,\exA) {};
  \node[ex lab, anchor=north, fill=white, inner sep=0.6pt] at (0,\exA-4.4) {$\mu_1^{0}$};
  \node[ex lab, anchor=north, fill=white, inner sep=0.6pt] at (4,\exA-4.4) {$\mu_2^{0}$};
  \node[ex pt, fill=exOne] at (1.6,\exA) {};
  \node[ex pt, fill=exTwo] at (2.2,\exA) {};
  \node[ex pt, fill=exTwo] at (4.6,\exA) {};

  \node[ex badge] at (\exL+0.115,\exB+2.6) {2};
  \node[ex title] at (\exL+0.32,\exB+1) {Reconstruct, verify};
  \node[ex sub]   at (\exL+0.32,\exB-7.5) {first mismatch: $x_2$};
  \draw[ex bnd=black!28] (2,\exB-9) -- (2,\exB+9);
  \draw[ex bnd=exOne] (2.4,\exB-9) -- (2.4,\exB+9);
  \node[ex prev=exOne] at (0,\exB) {};
  \draw[ex move=exOne] (0,\exB) -- (0.8,\exB);
  \node[ex cnA] at (0.8,\exB) {};
  \node[ex cnB] at (4,\exB) {};
  \node[ex lab, anchor=north, fill=white, inner sep=0.6pt] at (0.8,\exB-4.4) {$\mu_1^{(1)}$};
  \node[ex pt, fill=exOne] at (1.6,\exB) {};
  \node[ex pt, fill=exTwo] (exxb) at (2.2,\exB) {};
  \node[ex pt, fill=exTwo] at (4.6,\exB) {};
  \draw[ex ring] (exxb) circle (4.1pt);
  \pic at (1.6,\exB+9) {ex ok};
  \pic at (2.2,\exB+10.5) {ex no};
  \node[ex lab, text=exGrey, font=\exsz\bfseries, anchor=south] at (4.6,\exB+4.8) {?};

  \node[ex badge] at (\exL+0.115,\exC+2.6) {3};
  \node[ex title] at (\exL+0.32,\exC+1) {Repair, commit};
  \node[ex sub]   at (\exL+0.32,\exC-7.5) {same as \textsc{Online}};
  \node[ex cnA] at (1.2667,\exC) {};
  \node[ex cnB] at (4.3,\exC) {};
  \node[ex lab, anchor=north, fill=white, inner sep=0.6pt] at (1.2667,\exC-4.4) {$\mu_1$};
  \node[ex lab, anchor=north, fill=white, inner sep=0.6pt] at (4.3,\exC-4.4) {$\mu_2$};
  \node[ex pt, fill=exOne] at (1.6,\exC) {};
  \node[ex pt, fill=exOne] (exxc) at (2.2,\exC) {};
  \node[ex pt, fill=exTwo] at (4.6,\exC) {};
  \draw[ex ring] (exxc) circle (4.1pt);
  \pic at (1.6,\exC+9) {ex ok};
  \pic at (2.2,\exC+10.5) {ex ok};
  \pic at (4.6,\exC+9) {ex ok};
\end{tikzpicture}%
  \caption{EPOC on an example batch of three points in one dimension with
    two clusters. Colors are cluster labels, filled squares are centroids,
    outlined squares are their earlier positions, and short dashed lines
    are decision boundaries.
    (a)~\textsc{Online} labels one point at a time: $x_1$ joins cluster~1 and
    pulls $\mu_1$ toward $x_2$, so $x_2$ is then nearer $\mu_1$ than
    $\mu_2$ and joins cluster~1 too.
    (b)~EPOC runs each step in parallel: (1)~label all points against the
    frozen centroids $\mu_1^0$ and $\mu_2^0$, which puts $x_2$ in cluster~2;
    (2)~rebuild the centroids each point would have seen, such as
    $\mu_1^{(1)}$ after $x_1$, and check each label (\checkmark{} correct,
    $\times$ earliest mismatch, ? not yet trusted); (3)~fix that label and
    check again. The committed $\mu_1$ and $\mu_2$ equal those of
    \textsc{Online}; committing the first guesses would give a
    different $\mu_2$.}
  \Description{Two panels of horizontal number lines on a shared axis with a
    light grid, each line with three points and two centroids. Panel (a) is the sequential Online run: the cluster-1
    centroid moves right after each point, so the second point joins
    cluster 1. Panel (b) shows the three EPOC steps. Speculation with frozen
    centroids puts the second point in cluster 2. Verification after moving
    the centroid marks it as the earliest mismatch. After the repair, all
    labels are verified and the committed centroids match panel (a).}
  \label{fig:epoc-example}
\end{figure}
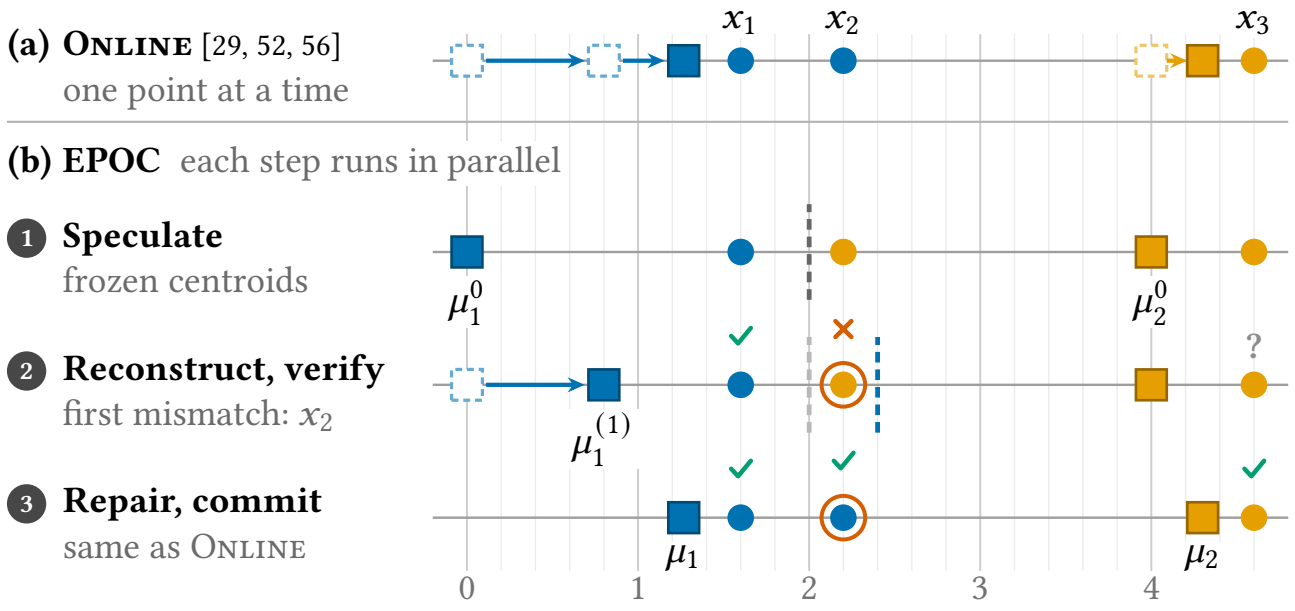

Exact Parallel Online Clustering (EPOC) solves this problem.
It assigns a batch against frozen centroids, reconstructs the implied
prefix states, verifies each assignment against its
prefix state, and repairs the earliest mismatch
(Figure~\ref{fig:epoc-example}).  The repair index
advances monotonically, yielding finite termination and exact
batch-by-batch equivalence.  A centroid-drift bound gives a
per-point margin certificate.  Only points whose assignment margin can
be crossed by centroid drift require verification.  Each batch may need
repair rounds in the worst case, but each point is repaired at
most once.

On synthetic benchmarks at moderate-to-high dimension, repairs are
rarely required, so a single parallel distance pass suffices.

EPOC offers two forms that differ only in floating-point
arithmetic.  Replay-exact EPOC applies MacQueen updates in their original
order and is bit-identical to \textsc{Online} under a fixed
configuration (Section~\ref{sec:method-exact}).
GEMM-EPOC uses general matrix-matrix multiplication (GEMM) while
retaining verified-label semantics up to
bounded floating-point effects.  On synthetic moderate-to-high
dimensional workloads, both variants reduce runtime relative to
\textsc{Online}, and quality is evaluated across nine datasets
(Section~\ref{sec:quality-runtime}).  The resulting single-pass trajectory
matches or exceeds the strongest completed multi-pass baseline on three
of nine datasets.

\section{Related Work}
\label{sec:related}

To our knowledge, no prior method parallelizes batched clustering with a
learned~$K$ while reproducing a prescribed sequential trajectory.  Prior
work covers parts of this setting: (1)~the centroid objective,
(2)~learning~$K$, (3)~incremental data access, and (4)~parallel
execution.  Acceleration may preserve the objective without learning
$K$; nonparametric or streaming methods may learn $K$ without preserving
a specified sequential trajectory.

\paragraph{Centroid objectives and acceleration.}
Lloyd and MacQueen updates define the squared-error centroid objective
~\cite{lloyd1982least,macqueen1967some,bottou1994convergence}.
Exact accelerations reduce its cost via
geometric bounds, GPU batching, or seeding
~\cite{elkan2003using,hamerly2010making,ding2015yinyang,yang2026flash,arthur2007kmeanspp,bahmani2012scalable,ackermann2012streamkm}.
Density and mode methods~\cite{ankerst1999optics,comaniciu2002mean},
vector-quantizing networks~\cite{fritzke1994growing},
and deep clustering~\cite{ronen2022deepdpm}
target different objectives or models, not exact reproduction of an
ordered centroid trajectory.  Objective-level acceleration alone leaves
adaptive cluster creation largely unresolved.

\paragraph{Learning the number of clusters.}
DP-Means opens a centroid beyond threshold~$\lambda$, arising as a
small-variance limit of Dirichlet-process mixtures where assignments
become hard (each point assigned to one cluster)
~\cite{ferguson1973bayesian,antoniak1974mixtures,kulis2012revisiting,broderick2013mad}.
This differs from posterior methods such as
Markov chain Monte Carlo, particle sampling, and variational inference
~\cite{neal2000markov,fearnhead2004particle,blei2006variational}.
DP-Means extensions, including Odashima's serial online/batch
variants~\cite{odashima2016split}, scale or generalize cluster creation
~\cite{jiang2017dace,kobayashi2021generalized,raykov2016what,wang2015dp,straub2015small},
but do not preserve a prescribed within-batch order.

\paragraph{Batched, streaming, and order-aware access.}
Under incremental access, the codebook updates from partial views.
Mini-batch methods update from subsets
~\cite{sculley2010web,newling2016nested}.
Streaming methods maintain single-pass summaries
~\cite{ailon2009streaming,zhang1996birch,guha2003clustering,meyerson-2001-online-facility-location,dasgupta-2022-online-kmeans-convergence},
including models that grow~$K$
~\cite{campbell2013dynamic,dinari2022sampling,casado2022dirichlet}.
Online variational and Gibbs methods target posterior inference
~\cite{hughes2013memoized,broderick-2013-streaming-variational-bayes,dinari2022sampling},
not a prescribed hard-assignment trajectory.  Work on irrevocable or
adversarial order studies approximation or consistency
~\cite{moshkovitz2021unexpected,bhattacharjee2021no,hess2020sequential,bhattacharjee2023online,gadekar2025label,chakraborty2025clustering,cohen2026delayed}.
Online order can degrade quality, but these works do not aim to reproduce
a specified sequential trajectory.

\paragraph{Parallel execution and guarantees.}
Parallel nonparametric clustering must distribute assignment work without
losing the state transitions that govern cluster creation.  Delayed
creation and parallel DP-Means address parts of this
~\cite{dinari2022revisiting,dinari2020scalable,pan2013optimistic,chang2013parallel},
building on parallel $k$-means infrastructure
~\cite{baligodugula2025efficient,kwedlo2019hybrid,mclaughlin2021new}.
P-DP-Means uses optimistic concurrency
control~\cite{kung1981optimistic,pan2013optimistic} to guarantee
equivalence to some serial schedule, not a prescribed one.
Straub et al.'s OIR~\cite[\S6]{straub2015small} repairs the earliest
inline cluster-creation conflict by restarting a suffix. EPOC instead
verifies assignments after centroid drift under delayed creation,
targeting a fixed MacQueen order.
MiniBatch PDC uses frozen-snapshot
assignments~\cite{dinari2022revisiting}, while DistStream preserves stream
update order under different micro-cluster
semantics~\cite{xu2020diststream}.  Speculative fixed-$K$ clustering and systems
work provide related speculate-validate-repair
structures~\cite{igescu2023improving,herlihy1993transactional,feng2012speculative},
but target different objectives or guarantees.

\paragraph{Massively parallel computation and coresets.}
With squared Euclidean distances and opening cost~$\lambda$, the
DP-Means objective is a facility-location objective.  In the massively
parallel computation (MPC) model, uniform facility location has fully
scalable $O(1)$-round, $O(1)$-approximation
algorithms~\cite{czumaj2024fully}.  Distributed methods scale facility
location to massive graphs~\cite{garimella2015scalable} and approximate
DP-Means at billion scale~\cite{monath2021scalable}, and coresets shrink
the input for DP-Means, $k$-means, and mixture
models~\cite{bachem2015coresets,ackermann2012streamkm,feldman2011scalable}.
These methods approximate the objective over the whole data set rather
than follow a prescribed assignment order, so they complement EPOC,
which parallelizes the order-dependent labeling inside each batch.

EPOC combines delayed creation with prefix-state verification and repair
to reproduce our specified MacQueen serialization for hard-assignment
DP-Means, rather than any serializable schedule.

\section{Preliminaries and notation}
\label{sec:prelim}


This section defines the data, the batches, and the sequential
reference that EPOC must reproduce.  We distinguish the centroid
codebook from the batch trajectory that produces it.  Given $N$ observations
$X = (x_1,\ldots,x_N)^\top \in \mathbb{R}^{N \times d}$,
let $\mathcal{C} = \{\mu_1,\ldots,\mu_K\} \subset
\mathbb{R}^d$ be a centroid codebook, and let each observation $x_i$
carry a label $z_i \in \{1,\ldots,K\}$ indicating its assigned
centroid $\mu_{z_i}$.
The codebook size $K = |\mathcal{C}|$ is determined by the data, a
threshold $\lambda > 0$, and $K_{\max}$, an optional
cap~\cite{kulis2012revisiting,dinari2022revisiting}.

Let batches $B_1,\ldots,B_T$ partition $\{1,\ldots,N\}$, with
$|B_t| \le b$ and $t=1,\ldots,T$ in fixed arrival order
~\cite{sculley2010web,dinari2022revisiting}.  Under delayed cluster
creation, at most one centroid is introduced per batch, after its points
are assigned and existing centroids are updated
~\cite{dinari2022revisiting}.  The next subsection formalizes the
trajectories allowed by this order and creation rule.

\subsection{Problem statement}
\label{sec:problem}

DP-Means augments the $k$-means distortion with a penalty on the cluster
count~\cite{lloyd1982least,kulis2012revisiting,dinari2022revisiting},
\begin{equation}
  \label{eq:objective}
  \min_{\mathcal{C},\, z,\, K}\
  \sum_{i=1}^{N} d(x_i, \mu_{z_i})+\lambda K ,
\end{equation}
where $d$ is a dissimilarity on $\mathbb{R}^d$ and $\lambda>0$ is the
corresponding creation threshold. The sequential rule opens a
centroid when a point's distance to every existing centroid exceeds the
threshold~\cite{kulis2012revisiting}.
For the algorithms studied here, we take
the squared Euclidean distance $d(x,\mu)=\|x-\mu\|_2^2$ throughout,
as in $k$-means and DP-Means.

Processing $B_1,\ldots,B_T$ in order yields a trajectory of codebooks
$\mathcal{C}_0, \ldots, \mathcal{C}_T = \mathcal{C}$, with
$K_t=|\mathcal{C}_t|$.  A pair $(\mathcal{C},z)$ is valid
if it terminates a trajectory satisfying three conditions:
(i)~$\mathcal{C}_t$ depends only on points in $B_1\cup\cdots\cup B_t$;
(ii)~$K_t-K_{t-1}\in\{0,1\}$, with creation only after a threshold
violation and $K\le K_{\max}$;
and (iii)~training labels $z_i$ are the irreversible
sequential assignments produced along that trajectory.  Then
inference assigns each test point to
$\arg\min_{1\le j\le K} d(x,\mu_j)$ against the final codebook.

Under ordered batches, the global optimum
of~\eqref{eq:objective} is unreachable (it may violate the sequential
constraints above).  We instead fix the trajectory of a specified
sequential reference and require a parallel algorithm to reproduce every
batch state exactly.

\section{Methodology}
\label{sec:method}

We parallelize labeling while preserving the sequential reference of
Section~\ref{sec:problem}.  EPOC does this by separating order-dependent
label decisions from order-invariant centroid updates.  In that reference,
each label depends on centroids displaced by earlier points, but the
resulting centroid updates reduce to order-invariant sufficient statistics
once those labels are fixed (Section~\ref{sec:method-order}).  EPOC
recovers the sequential labels by speculate--reconstruct--verify--repair
(Sections~\ref{sec:method-epoc}--\ref{sec:method-exact}), then commits
the resulting statistics in parallel.  Harmonic drift certificates,
which bound each centroid's movement within a batch by the harmonic sum
$\sum_{j} D/(n_k^0+j)$ of Lemma~\ref{lem:drift}, prune
verification and delayed-creation scans
(Sections~\ref{sec:method-drift}--\ref{sec:method-creation}).  GEMM-EPOC
implements speculation with GEMM and rounding-aware certificates
(Section~\ref{sec:method-gemm}).

Let $n_k$ be the count of centroid $k$.  Write one batch's ordered
points as $x_1,\ldots,x_b$, its snapshot state as $(\mu_k^0,n_k^0)$
with $\mu_k^0:=\mu_k^{t-1}$, and $K:=K_{t-1}$.  A new centroid
starts at $n_k=1$.

\begin{convention}[Deterministic tie-breaking]
\label{conv:ties}
Every $\arg\min$ over centroids returns the smallest index attaining
the minimum, and every $\arg\max$ over batch positions returns the
first (smallest) position attaining the maximum.  All algorithms in
this section, including the sequential reference, use this rule.
\end{convention}

\subsection{The sequential online reference}
\label{sec:method-online}

We define a specified sequential reference whose trajectory EPOC reproduces.
Several sequential clustering schedules are valid targets, including
Lloyd batch iteration within each mini-batch~\cite{lloyd1982least}
and the original DP-Means pass without delayed
creation~\cite{kulis2012revisiting}.
Our \textsc{Online} reference~\cite{macqueen1967some,kulis2012revisiting,dinari2022revisiting}
(Algorithm~\ref{alg:online}) is one such schedule. It combines three
components from prior work.\footnote{The
name \textsc{Online} refers to MacQueen's online centroid
update~\cite{macqueen1967some}, not to the online-learning paradigm
in the $k$-means literature.}
We choose MacQueen's sequential assign--update
loop~\cite{macqueen1967some} because it yields a fixed left-to-right
schedule within each batch.
Point $i$ sees updates from points $1,\ldots,i-1$.  After
incrementing $n_k$, the reference applies the mini-batch
$k$-means update~\cite{sculley2010web},
\begin{equation}
  \label{eq:online-update}
  \mu_k \;\leftarrow\;
  \Bigl(1 - \tfrac{1}{n_k}\Bigr)\,\mu_k + \tfrac{1}{n_k}\, x .
\end{equation}
DP-Means supplies the $\lambda$
threshold~\cite{kulis2012revisiting}.
Delayed creation~\cite{dinari2022revisiting} adds at most one centroid
per batch (the point farthest from the updated codebook whose squared
distance exceeds $\lambda$), provided $K<K_{\max}$.

\begin{algorithm}[t]
\caption{\textsc{Online}~\cite{macqueen1967some,kulis2012revisiting,dinari2022revisiting}: the sequential online reference}
\label{alg:online}
\begin{algorithmic}[1]
\Require batches $B_1,\ldots,B_T$, creation threshold $\lambda$, and cap~$K_{\max}$
\State $K \gets 1$;\quad $\mu_1 \gets$ first point;\quad $n_1 \gets 1$
\For{$t = 1,\ldots,T$}
  \State let $B_t = (x_1,\ldots,x_b)$ in within-batch order
  \For{$i = 1,\ldots,b$}
    \Statex \Comment{sequential: each point sees drifted centroids}
    \State $z_i \gets \arg\min_{1 \le k \le K} \|x_i - \mu_k\|_2^2$ \Comment{Eq.~\eqref{eq:online-update}}
    \State $n_{z_i} \gets n_{z_i} + 1$
    \State $\mu_{z_i} \gets
           \bigl(1 - \tfrac{1}{n_{z_i}}\bigr)\mu_{z_i}
           + \tfrac{1}{n_{z_i}}\, x_i$
  \EndFor
  \Statex \Comment{delayed creation: worst point vs.\ updated codebook}
  \State $j^{\star} \gets \arg\max_{1 \le i \le b}\,
         \min_{1 \le k \le K} \|x_i - \mu_k\|_2^2$
  \If{$\min_k \|x_{j^{\star}} - \mu_k\|_2^2 > \lambda$
      \textbf{ and } $K < K_{\max}$}
    \State $K \gets K + 1$;\quad $\mu_K \gets x_{j^{\star}}$;\quad
           $n_K \gets 1$
  \EndIf
\EndFor
\end{algorithmic}
\end{algorithm}

Labels depend on centroids, which depend on prior labels.  A
frozen-snapshot assignment (as in
Algorithm~5 of~\cite{dinari2022revisiting} and in Sculley's mini-batch
$k$-means~\cite{sculley2010web}) breaks this dependency and parallelizes
but changes the clustering.
Under delayed creation, Algorithm~\ref{alg:online} opens a centroid
only after the within-batch loop, so $K$ is fixed during assignment and
the bottleneck to parallelizing \textsc{Online} is centroid drift, not
cluster creation.

\subsection{Order-invariance of the online update}
\label{sec:method-order}

Once labels are fixed, centroid updates no longer depend on within-batch
order, which is what lets EPOC commit in parallel.  For fixed labels,
Equation~\eqref{eq:online-update} is MacQueen's
running mean~\cite[\S2.1]{macqueen1967some}.  If centroid $k$ receives
$x_{j_1},\ldots,x_{j_m}$, then
\begin{equation}
  \label{eq:recursion}
  \mu_k^{(i)}
  = \Bigl(1 - \tfrac{1}{n_k^0 + i}\Bigr)\,\mu_k^{(i-1)}
    + \tfrac{1}{n_k^0 + i}\, x_{j_i},
  \;
  \mu_k^{(0)} = \mu_k^0,
  \; i = 1,\ldots,m .
\end{equation}

\begin{lemma}[Order-invariance of updates]
\label{lem:order}
For any ordering $j_1,\ldots,j_m$ of points assigned to centroid
$k$, Equation~\eqref{eq:recursion} terminates at
\begin{equation*}
  \mu_k^{(m)}
  = \frac{n_k^0\, \mu_k^0 + \sum_{i=1}^{m} x_{j_i}}{n_k^0 + m} .
\end{equation*}
In particular, the final centroid depends on the assignments only
through the set of assigned points, not their order.
\end{lemma}

\begin{corollary}[Parallel reduction form]
\label{cor:reduction}
Given fixed labels $z_1,\ldots,z_b$ for a batch, define per-centroid
sufficient statistics
\begin{equation*}
  S_k = \sum_{i \,:\, z_i = k} x_i,
  \qquad
  m_k = \bigl|\{\, i : z_i = k \,\}\bigr| .
\end{equation*}
Both are parallel reductions, and the end-of-batch
state of \textsc{Online} is recovered exactly by
\begin{equation*}
  \mu_k \;\leftarrow\; \frac{n_k^0\, \mu_k^0 + S_k}{n_k^0 + m_k},
  \qquad
  n_k \;\leftarrow\; n_k^0 + m_k,
  \qquad k = 1,\ldots,K .
\end{equation*}
\end{corollary}

Corollary~\ref{cor:reduction} is immediate: updates with other labels
never access centroid $k$'s state, so Lemma~\ref{lem:order} applied to
$\{x_i : z_i = k\}$ gives the stated centroid and count.  The
sufficient statistic $(m_k, S_k)$ is additive over disjoint sets,
matching BIRCH's Clustering Feature
additivity~\cite[\S4, Def.~4.1 and Thm.~4.1]{zhang1996birch}, and the
$K$ states are disjoint and update in parallel.

\begin{corollary}[Prefix states]
\label{cor:prefix}
Given any (possibly guessed) labels $\hat z_1,\ldots,\hat z_b$, the
state that centroid $k$ would occupy after the first $i$ points of the
batch have been processed under those labels is
\begin{equation}
  \label{eq:prefix}
  \mu_k^{(i)}
  = \frac{n_k^0\, \mu_k^0 + \sum_{j \le i,\ \hat z_j = k} x_j}
         {n_k^0 + \bigl|\{\, j \le i : \hat z_j = k \,\}\bigr|} ,
  \qquad i = 0,1,\ldots,b ,
\end{equation}
and depends only on the labels of positions $1,\ldots,i$.  The prefix
states of distinct centroids involve disjoint subsets of the batch, so
they can be built in parallel over $k$, with sequential prefix
accumulation only within each centroid.
\end{corollary}

Corollary~\ref{cor:prefix} likewise follows by applying
Lemma~\ref{lem:order} to $x_1,\ldots,x_i$: the closed form,
Equation~\eqref{eq:prefix}, depends on the labels only through
position $i$ and uses disjoint index sets for distinct $k$.
Thus only recovering labels under drift remains sequential
(Appendix~\ref{app:proof-order}).

\subsection{Exact parallel online clustering}
\label{sec:method-epoc}

\begin{algorithm}[t]
  \caption{Exact Parallel Online Clustering (EPOC): one batch}
  \label{alg:epoc}
  \resizebox{\linewidth}{!}{%
  \begin{minipage}{1.15\linewidth}
  \begin{algorithmic}[1]
  \Require batch $(x_1,\ldots,x_b)$, snapshot $\{\mu_k^0, n_k^0\}_{k=1}^{K}$,
           creation threshold $\lambda$, and cap $K_{\max}$
  \State \textbf{Speculate} (once, parallel over points):
  \Statex \hspace{25pt} $\hat z_i \gets \arg\min_{1 \le k \le K} \|x_i - \mu_k^0\|_2^2$
         \ for all $i$
         \label{line:speculate}
  \Repeat
    \State \textbf{Reconstruct} (parallel over centroids):
    \Statex \hspace{50pt} build prefix states $\mu_k^{(i)}$ from $\hat z$
           via Eq.~\eqref{eq:prefix}
           \label{line:reconstruct}
    \State \textbf{Verify} (parallel over points):
    \Statex \hspace{50pt} $z_i^{*} \gets \arg\min_{1 \le k \le K}
            \|x_i - \mu_k^{(i-1)}\|_2^2$ \ for all $i$
           \label{line:verify}
    \State $i^{\star} \gets \min\{\, i : \hat z_i \ne z_i^{*} \,\}$,
           \ with $i^{\star} := b + 1$ if no mismatch exists
    \If{$i^{\star} \le b$}
       \State \textbf{Repair:}\quad
              $\hat z_{i^{\star}} \gets z_{i^{\star}}^{*}$
              \Comment{authoritative, never revisited}
       \label{line:repair}
    \EndIf
  \Until{$i^{\star} = b + 1$}
  \State \textbf{Commit} (parallel over centroids):
  \Statex \hspace{50pt} $\mu_k \gets \dfrac{n_k^0 \mu_k^0 + S_k}{n_k^0 + m_k}$,\quad
         $n_k \gets n_k^0 + m_k$
         \Comment{Corollary~\ref{cor:reduction}}
  \State \textbf{Delayed creation:}\quad worst-point scan,
         $\lambda$-test, and creation on the post-update codebook,
         exactly as at the end of each batch of
         Algorithm~\ref{alg:online}
  \end{algorithmic}
  \end{minipage}%
  }
  \end{algorithm}

Centroid updates are order-invariant once labels are fixed, so the
remaining task is to recover the sequential labels under centroid drift.
Algorithm~\ref{alg:epoc} uses speculate, reconstruct, verify, and repair.
It assigns all points against the frozen snapshot in parallel,
reconstructs prefix states (Corollary~\ref{cor:prefix}),
verifies every assignment against its prefix state in parallel, and
repairs the earliest mismatch until a fixpoint.  Agreement after the
earliest mismatch is provisional, so only the preceding prefix is trusted.
Figure~\ref{fig:epoc-example} traces these steps on an example batch: the tick on
$x_1$ is the trusted prefix (Lemma~\ref{lem:prefix-exact}), the cross on
$x_2$ is the earliest mismatch $i^{\star}=2$, and its repair is never
revisited (Lemma~\ref{lem:progress}).
Speculation (line~\ref{line:speculate}) runs once:
re-running it would restore the same $\hat z$ under
Convention~\ref{conv:ties}, undo every repair, and loop forever.
At the fixpoint, EPOC commits
sufficient statistics (Corollary~\ref{cor:reduction}) and applies the
same delayed creation rule as \textsc{Online}.
The unpruned loop re-verifies all $b$ points per round, costing
$O(bKd/p + R \cdot bKd/p)$ with $R \le b$ repairs on $p$ processors.
Corollary~\ref{cor:pruning} restricts verification to
uncertified points, cutting per-round cost
below $O(bKd/p)$.

\subsection{Exactness}
\label{sec:method-exact}

We define exactness as reproducing the sequential reference
\textsc{Online} batch by batch, matching labels, centroids, counts, and
cluster count after every batch.  This establishes exactness
in exact arithmetic.
Let $z_1^{\mathrm{seq}},\ldots,z_b^{\mathrm{seq}}$ and
$\{\mu_k^{\mathrm{seq},(i)}\}$ denote the labels and prefix centroid
states of \textsc{Online} from the same snapshot under
Convention~\ref{conv:ties}.

The argument has four steps.  First, labels and states
agree with \textsc{Online} before the earliest mismatch
(Appendix~\ref{app:proof-prefix-exact}).
\begin{lemma}[Prefix exactness]
\label{lem:prefix-exact}
Consider any repair round of Algorithm~\ref{alg:epoc} with current
labels $\hat z$, reconstructed states $\mu_k^{(i)}$, verification
labels $z_i^{*}$, and earliest mismatch $i^{\star}$ (with
$i^{\star} = b+1$ if there is none).  Then for every $i < i^{\star}$
and every $k$,
\begin{equation*}
  \hat z_i = z_i^{\mathrm{seq}}
  \qquad\text{and}\qquad
  \mu_k^{(i)} = \mu_k^{\mathrm{seq},(i)} .
\end{equation*}
\end{lemma}

Second, each repair advances the earliest mismatch, so the loop cannot
revisit a corrected position (Appendix~\ref{app:proof-progress}).
\begin{lemma}[Strict progress]
\label{lem:progress}
Let $i^{\star}_r$ denote the earliest mismatch at round $r$, and
suppose line~\ref{line:repair} sets
$\hat z_{i^{\star}_r} \leftarrow z_{i^{\star}_r}^{*}$.  Then the
earliest mismatch of round $r+1$ satisfies
$i^{\star}_{r+1} > i^{\star}_r$.  In particular, no repaired position
is ever repaired again.
\end{lemma}

Together, the two lemmas yield exactness for a single batch.
\begin{theorem}[Within-batch exactness]
\label{thm:batch}
The repair loop of Algorithm~\ref{alg:epoc} terminates after at most
$b$ repairs.  Upon termination,
$\hat z_i = z_i^{\mathrm{seq}}$ for every $i \in \{1,\ldots,b\}$, and
the centroids and counts produced by the commit step equal those of
\textsc{Online} at batch end.
\end{theorem}

Indeed, Lemma~\ref{lem:progress} strictly increases the earliest
mismatch index, so at most $b$ repairs precede $i^{\star} = b+1$.
Lemma~\ref{lem:prefix-exact} then makes every label sequential, and
Corollary~\ref{cor:reduction} with Lemma~\ref{lem:order} gives
identical final centroids and counts.

Finally, batch induction lifts within-batch exactness to the full
trajectory, including delayed creation
(Appendix~\ref{app:proof-endtoend}).
\begin{theorem}[End-to-end equivalence]
\label{thm:endtoend}
Run Algorithm~\ref{alg:epoc} on every batch of any batch sequence
$B_1,\ldots,B_T$, from the same initialization as
Algorithm~\ref{alg:online}.  Then the entire state trajectory, namely labels,
centroids, counts, and number of centroids after every batch, is
identical to that of \textsc{Online}.
\end{theorem}

The structural requirement is that state updates commute once
discrete choices are fixed, which is exactly
Corollary~\ref{cor:reduction}.

Whereas exactness (Theorem~\ref{thm:endtoend}) holds in exact arithmetic,
we define bit-exactness as producing, under floating-point arithmetic,
the same labels, centroids, and counts as \textsc{Online} after every
batch, bit for bit.  The closed-form mean and
Equation~\eqref{eq:recursion} can round differently and flip a
near-tie, so the closed-form commit variant (which uses the closed-form mean
rather than replaying Equation~\eqref{eq:recursion}) need not be
bit-exact.  Controlled replay of Equation~\eqref{eq:recursion} restores
bit-exactness under a fixed configuration, as follows
(Appendix~\ref{app:proof-bitexact}).
\begin{proposition}[Bit-exact reproduction under a fixed configuration]
\label{prop:bitexact}
Assume deterministic floating-point operations on identical
operands~\cite{ieee7542019,goldberg1991} under a fixed configuration,
with EPOC matching \textsc{Online}'s operation sequence.
Modify Algorithm~\ref{alg:epoc} so that
\begin{enumerate}
\item[(i)] reconstruction computes prefix states by
  replaying Equation~\eqref{eq:recursion} within each centroid, in
  within-batch point order (sequential within a centroid, parallel
  across centroids);
\item[(ii)] the commit step likewise replays Equation~\eqref{eq:recursion}
  instead of evaluating the closed form, and
\item[(iii)] speculation and verification evaluate distances with the
  same per-pair arithmetic, in the same order, and with the same
  tie-breaking (Convention~\ref{conv:ties}) as \textsc{Online}.
\end{enumerate}
Then, executed in floating point, the algorithm produces
labels, centroids, and counts bit-identical to those of
\textsc{Online} after every batch.
\end{proposition}
Bit-exactness is therefore intra-configuration
(replay-exact). It does
not imply cross-platform reproducibility, and different compilers,
BLAS backends, fused multiply-add (FMA), or reassociation can diverge.
Reproducible summation methods~\cite{demmel2013numerical} provide a
complementary route when cross-platform reduction identity is required.
Theorem~\ref{thm:endtoend} and Proposition~\ref{prop:bitexact} assert
equality to a prescribed \textsc{Online} trajectory under identical
initialization, batches, and order (a reproducibility and audit
guarantee).
OpenMP parallelizes speculation and prefix work.  Under the fixed
configuration of Section~\ref{sec:method-drift}, scheduling affects
throughput only, not replay exactness.

GEMM-EPOC prioritizes throughput while retaining verified-label semantics.
Replay is serial within a centroid, so large $m_k$ serializes that
centroid's updates.  GEMM-EPOC evaluates prefix states lazily through
the closed form in Equation~\eqref{eq:prefix}.  For each point under verification,
only $\{\mu_k^{(i-1)}\}_k$ is formed via prefix sums over that
centroid's earlier members, avoiding the $O(bd)$ cost of storing all
prefix states per centroid. Commits use $O(Kd)$ via
Corollary~\ref{cor:reduction}.  By Lemma~\ref{lem:order}, both equal
replay in exact arithmetic.  In floating point, verify--repair
yields labels exact with respect to reconstructed prefix arithmetic,
but closed-form commits and GEMM distances can differ from
\textsc{Online}'s scalar sequence, so GEMM-EPOC is not bit-identical.
Small empirical centroid gaps
(Section~\ref{sec:quality-runtime}) support practical agreement.
Table~\ref{tab:variants} summarizes the trade-off.

\begin{table}[t]
\centering
\caption{EPOC vs.\ GEMM-EPOC trade-offs relative to \textsc{Online}.}
\label{tab:variants}
\small
\resizebox{\linewidth}{!}{%
\begin{tabular}{@{}lcc@{}}
\toprule[2pt]
& EPOC (replay) & GEMM-EPOC (closed form) \\
\midrule[1pt]
\multirow{3}{*}{Centroid state}
  & \multirow{3}{*}{bit-identical to \textsc{Online}}
  & equivalent in exact arithmetic. \\
  & & empirical centroid gap ${\le}10^{-11}$ \\
  & & (theoretical GEMM rounding bound
      ${\sim}10^{-3}$) \\
Speculate &
  scalar distances &
  matrix multiplication \\
Commit &
  replay Equation~\eqref{eq:recursion} &
  closed-form mean (Corollary~\ref{cor:reduction}) \\
Bottleneck &
  within-centroid replay &
  matrix-multiply bandwidth \\
\bottomrule[2pt]
\end{tabular}%
}
\end{table}

\subsection{Drift analysis and a certificate for speculation}
\label{sec:method-drift}

Exactness is independent of speculation quality, but cost depends on
repairs.  We bound drift
(Appendix~\ref{app:proof-drift}) and certify points whose snapshot
margin guarantees label stability
(Appendix~\ref{app:proof-margin}).

\begin{lemma}[Harmonic drift bound]
\label{lem:drift}
Consider the sequential run of \textsc{Online} on a batch, and let
\begin{equation*}
  D := \max_{1 \le i \le b}
       \bigl\| x_i - \mu_{z_i^{\mathrm{seq}}}^{\mathrm{seq},(i-1)}
       \bigr\|_2
\end{equation*}
be the maximum assignment distance observed in the sequential
run.  If centroid $k$
enters with count $n_k^0$ and receives $m_k$ assignments, then every
intermediate position of centroid $k$ during the batch satisfies
\begin{equation*}
  \bigl\| \mu_k^{\mathrm{seq},(i)} - \mu_k^0 \bigr\|_2
  \;\le\;
  \Delta_k
  := \sum_{j=1}^{m_k} \frac{D}{n_k^0 + j}
  \;\le\;
  D \,\ln\!\Bigl(1 + \frac{m_k}{n_k^0}\Bigr),
  \qquad 0 \le i \le b .
\end{equation*}
\end{lemma}

The a priori certificate below substitutes $m_k\le b$ and the maximum
snapshot nearest-centroid distance.  Intermediate-state control, not
only final-state control, is required.

\begin{proposition}[Drift-margin label stability]
\label{prop:margin}
For each $k$, let $\Delta_k$ be any bound such that every intermediate
position of centroid $k$ during the sequential run stays within
distance $\Delta_k$ of $\mu_k^0$ (e.g.\ the bound of
Lemma~\ref{lem:drift}).  Define the snapshot margin of point
$x_i$ as
\begin{equation*}
  m_i :=
  \min_{k \ne \hat z_i}
  \Bigl( \|x_i - \mu_k^0\|_2 - \|x_i - \mu_{\hat z_i}^0\|_2 \Bigr),
\end{equation*}
where $\hat z_i$ is the speculated (snapshot-nearest) label.  If
\begin{equation*}
  m_i \;>\; \Delta_{\hat z_i} + \max_{k \ne \hat z_i} \Delta_k ,
\end{equation*}
then $z_i^{\mathrm{seq}} = \hat z_i$, regardless of where in the batch
$x_i$ occurs.
\end{proposition}

\paragraph{An a priori certificate.}
We remove the unknown $D$ by a self-consistent bound
(Appendix~\ref{app:proof-apriori}).

\begin{proposition}[A priori drift bound]
\label{prop:apriori}
Let
\begin{equation*}
  D_0 := \max_{1 \le i \le b}\, \min_{1 \le k \le K}
         \|x_i - \mu_k^0\|_2 ,
  \qquad
  L := \ln\!\Bigl(1 + \frac{b}{\min_k n_k^0}\Bigr) ,
\end{equation*}
both computable from the snapshot state and the speculation pass
alone.  If $L < 1$, then every intermediate position of every centroid
during the sequential run of the batch satisfies
\begin{equation*}
  \bigl\| \mu_k^{\mathrm{seq},(i)} - \mu_k^0 \bigr\|_2
  \;\le\; \Delta
  := \frac{D_0\, L}{1 - L} .
\end{equation*}
\end{proposition}

When $L\ge1$, the a priori certificate is unavailable and all
points must be verified.  As $L\to1^-$, the bound grows without limit
and the certificate becomes vacuous (it certifies nothing).
Correctness still follows from verification and repair.
This pruning generalizes
moving-center triangle-inequality
bounds~\cite[Lemmas~1--2]{elkan2003using}
(Appendix~\ref{app:proof-pruning}).

\begin{corollary}[Certified-point pruning]
\label{cor:pruning}
Fix a batch of size $b$ and let $\Delta$ be any a priori valid uniform
drift bound, a number computable before the sequential labels are
known, such that in the sequential run every intermediate position of
every centroid stays within $\Delta$ of its snapshot position (e.g.\
$\Delta = D_0 L / (1 - L)$ whenever $L < 1$, by
Proposition~\ref{prop:apriori}).  Call point $i$ certified if
its snapshot margin satisfies $m_i > 2\Delta$, and let $U$ be the set
of uncertified points.  Then Algorithm~\ref{alg:epoc} remains exact
when its verify and repair steps
(lines~\ref{line:verify}--\ref{line:repair}) scan only points in $U$.
\begin{enumerate}
\item (No hidden mismatches.)  A certified point's label is
  never modified by any repair, and its speculated label already
  equals its sequential label.
\item (Exactness of the pruned loop.)  The pruned repair loop
  terminates after at most $|U|$ repairs, and upon termination
  $\hat z_i = z_i^{\mathrm{seq}}$ for all
  $i \in \{1,\ldots,b\}$.  The committed centroids and counts equal the
  sequential ones as in Theorem~\ref{thm:batch}.
\end{enumerate}
\end{corollary}

Tracking second-nearest distances makes certification $O(b)$ beyond
speculation and reduces verification to $O(|U|Kd)$ per round.  If
$L\ge1$, full verification applies, including growth-phase batches in
which a young centroid makes the global bound unavailable.  For $K=1$, every point is
vacuously certified.  The pruning argument above is exact-arithmetic.
Floating-point rounding can cause the computed $\Delta$ to slightly
underestimate the true drift.  Our implementation inflates $\Delta$ by
$1{+}10^{-9}$ as an engineering safety margin.  This factor is not a
theorem hypothesis, and Theorems~\ref{thm:batch}
and~\ref{thm:endtoend} do not assume it.  Replay exactness with pruning
requires only that the inflated bound remain conservative.
All exactness runs use one controlled build: IEEE~754 double
precision, \texttt{-O3} without \texttt{-ffast-math}, reassociation,
FMA contraction, or FTZ/DAZ, scalar distances without BLAS, centroids
committed by serial accumulation, and ties broken by
Convention~\ref{conv:ties}.  \textsc{Online} shares this build, so
Proposition~\ref{prop:bitexact} applies.
Drift scales as $D\ln(1+m_k/n_k^0)$, so repairs concentrate in early
batches and near decision boundaries.  Adversarial batches can still
require $\Theta(b)$ repairs, giving $O(b^2Kd/p)$ work under full
re-verification. The certificate provides average-case pruning.

\subsection{Pruned delayed cluster creation}
\label{sec:method-creation}

The same drift certificate also prunes delayed creation
(Appendix~\ref{app:proof-nearest-stability}).
Without it, creation needs a second $O(bKd)$ pass for
$\max_i\min_k\|x_i-\mu_k^{\mathrm{final}}\|_2^2$.

\begin{lemma}[Nearest-distance stability]
\label{lem:nearest-stability}
Let $\Delta$ be an a priori valid uniform drift bound in the sense of
Corollary~\ref{cor:pruning}.  Writing
$d_i^0 := \min_k \|x_i - \mu_k^0\|_2$
(the nearest snapshot distance, a speculation byproduct) and
$d_i^{f} := \min_k \|x_i - \mu_k^{\mathrm{final}}\|_2$, every point
satisfies
\begin{equation*}
  \bigl| d_i^{f} - d_i^0 \bigr| \;\le\; \Delta .
\end{equation*}
\end{lemma}

\begin{corollary}[Creation-scan pruning]
\label{cor:creation-pruning}
Let $D_0 := \max_i d_i^0$ (a speculation byproduct) and let $\Delta$
be valid.  Then we have
\begin{enumerate}
\item (Skip.)  If $K = K_{\max}$, or
  $(D_0 + \Delta)^2 \le \lambda$, no centroid is created and the scan
  can be skipped entirely.
\item (Candidate set.)  Every maximizer of $d^{f}$ lies in
  $C := \{\, i : d_i^0 \ge D_0 - 2\Delta \,\}$.  Recomputing exact
  distances to the post-update codebook only over $C$ therefore
  returns the same worst point, the same worst distance, and the same
  creation decision as the full scan.  With identical per-point
  arithmetic the created centroid is identical as well.
\end{enumerate}
\end{corollary}

Part~(1) is immediate at the $K$ cap.  Otherwise,
Lemma~\ref{lem:nearest-stability} gives
$d_i^{f} \le d_i^0 + \Delta \le D_0 + \Delta$ for all $i$, so
$\max_i (d_i^{f})^2 \le (D_0 + \Delta)^2 \le \lambda$ and the creation
test fails.  For part~(2), let $i^{*}$
attain $D_0$, so $d_{i^{*}}^{f} \ge D_0 - \Delta$.  For any
$i \notin C$,
\begin{equation*}
  d_i^{f} \;\le\; d_i^0 + \Delta
  \;<\; (D_0 - 2\Delta) + \Delta
  \;=\; D_0 - \Delta
  \;\le\; d_{i^{*}}^{f},
\end{equation*}
so no maximizer lies outside $C$, and Convention~\ref{conv:ties}
preserves the global $\arg\max$.

Candidate detection costs $O(b)$ and recomputation $O(|C|Kd)$.  If
$\Delta$ is unavailable, the full scan runs.  With
Corollary~\ref{cor:pruning}, the dense work after speculation is confined
to the uncertified set~$U$ and the creation candidate set~$C$.
The same non-theorem floating-point inflation of $\Delta$ still applies.

\subsection{Speculation by matrix multiplication}
\label{sec:method-gemm}

GEMM-EPOC accelerates speculation by rewriting squared Euclidean
distances as
\begin{equation*}
  \|x - \mu\|_2^2 = \|x\|_2^2 - 2\, x^{\top}\mu + \|\mu\|_2^2 ,
\end{equation*}
so the cross term is one GEMM.  Association order in that GEMM changes
rounding, so the certificates need an explicit error bound
(Appendix~\ref{app:proof-gemm}).

\begin{lemma}[GEMM distance rounding]
\label{lem:gemm}
Let $\\M^2 := \max\bigl( \max_i \|x_i\|_2^2, \max_k \|\mu_k^0\|_2^2 \bigr)$
and let $\varepsilon$ be the unit roundoff.  The computed squared
distance $\tilde s_{ik}$ (three inner products of length at most $d$,
two additions, clamped at $0$) satisfies
\begin{equation*}
  \bigl| \tilde s_{ik} - \|x_i - \mu_k^0\|_2^2 \bigr|
  \;\le\; \eta^2 := C_g\, d\, \varepsilon\, M^2 ,
\end{equation*}
with a constant $C_g$ (the standard model of floating-point
arithmetic~\cite{higham2002} gives $C_g\, d \approx 4(d + 2)$ for
$d\varepsilon \le \tfrac12$). Our implementation uses the
conservative closed form $\eta^2 = 8(d+4)\,\varepsilon\,M^2$.
Consequently, the computed distance
$\tilde d_{ik} = \sqrt{\tilde s_{ik}}$ satisfies
$|\tilde d_{ik} - d_{ik}| \le \eta$.
\end{lemma}

\begin{corollary}[Certification under GEMM rounding]
\label{cor:gemm-cert}
Compute margins from GEMM distances and certify point $i$ if and only
if its computed margin satisfies $\tilde m_i > 2\Delta + 4\eta$.
Then (i)~the GEMM argmin equals the exact snapshot argmin
$\hat z_i$, and (ii)~the exact margin satisfies $m_i > 2\Delta$.
Hence Corollary~\ref{cor:pruning} applies verbatim.  Every certified
label equals the sequential label.
\end{corollary}

\begin{table}[t]
\centering
\caption{Per-batch parallel asymptotic time.
  $b$ is the batch size, $K$ the number of centroids, $d$ the
  dimension, $p$ the number of processors, and $R\le b$ the
  number of repair iterations.
  Each full assignment or verification pass performs $O(bKd)$
  distance arithmetic.}
\label{tab:complexity}
\small
\resizebox{\linewidth}{!}{%
\begin{tabular}{@{}lcc@{}}
\toprule[2pt]
Method & Parallel time & Sequential DP-Means semantics \\
\midrule[1pt]
\textsc{Online} (reference)  & $\Theta(bKd)$ (serial) & exact (by definition) \\
MiniBatch PDC-DP-Means & $O(bKd/p)$             & violated (frozen assignment) \\
EPOC (ours)              & $O(bKd/p + R \cdot bKd/p)$        & bit-exact \\
GEMM-EPOC (ours)      & $O(bKd/p + R \cdot bKd/p)$        & up to GEMM rounding \\
\bottomrule[2pt]
\end{tabular}%
}
\end{table}

Corollary~\ref{cor:gemm-cert} follows from Lemma~\ref{lem:gemm}.  First,
the exact margin satisfies
$m_i \ge \tilde m_i - 2\eta > 2\Delta + 2\eta$, proving~(ii).
Second, for the exact argmin $k_1$ and any other centroid $k_2$,
the chain
\begin{equation*}
  \tilde d_{i k_1} \le d_{i k_1} + \eta
  < d_{i k_2} - \eta \le \tilde d_{i k_2}
\end{equation*}
uses $m_i > 2\eta$, so the computed argmin is uniquely correct and the
margin clears Corollary~\ref{cor:pruning}'s threshold.

\begin{table*}[t]
  \centering
  \ra{1.15}
  \small
  \caption{Test NMI (mean over ten runs;
    higher is better).
    Multi-pass run until convergence.
    Mini-batch perform batchwise updates.
    \textbf{Bold} is the best;
    \protect\colorbox{gray!25}{gray}: best among MiniBatch methods.
    $^\dagger$true cluster count~$K$ given;
    ---~omitted due to time limit.}
  \label{tab:baselines}
  \setlength{\tabcolsep}{2pt}
  \footnotesize
  \begin{tabular*}{\textwidth}{@{\extracolsep{\fill}}%
    c @{} l @{} r @{\hspace{-30pt}}%
    *{9}{D@{}} D @{}%
  }
    \toprule[2pt]
    & & \tabmethodheader
    & \tabdataset{2D Gaussian}
    & \tabdataset{10D Gaussian}
    & \tabdataset{MNIST}
    & \tabdataset{Fashion-MNIST}
    & \tabdataset{INFMNIST}
    & \tabdataset{ImageNet100}
    & \tabdataset{ImageNet1K}
    & \tabdataset{CoverType}
    & \tabdataset{KDDCup99\\(10\%)} & \\
    \midrule[1pt]
    \rowgrouplabel{8}{\textbf{Multi-pass}}
    & \multirow{2}{*}{Parametric$^\dagger$}
    & \tabmethod{K-Means~\cite{lloyd1982least}}
    & \nmistat{0.873}{0.004} & \nmistat{0.621}{0.006} & \nmistat{0.508}{0.002} & \nmistatbf{0.521}{0.005} & \nmistat{0.413}{0.002} & \nmistat{0.626}{0.003} & \tbd & \nmistat{0.172}{0.019} & \nmistat{0.288}{0.229}  & \\
    & & \tabmethod{MiniBatch~K-Means~\cite{sculley2010web}}
    & \nmistat{0.871}{0.004} & \nmistat{0.602}{0.021} & \nmistat{0.443}{0.032} & \nmistat{0.493}{0.032} & \nmistat{0.377}{0.018} & \nmistat{0.615}{0.003} & \nmistatbf{0.585}{0.001} & \nmistat{0.134}{0.034} & \nmistat{0.465}{0.131}  & \\
    \cmidrule(lr){2-13}
    & \multirow{2}{*}{Serial}
    & \tabmethod{DP-Means~\cite{kulis2012revisiting}}
    & \nmistat{0.880}{0.002} & \nmistat{0.655}{0.000} & \nmistat{0.518}{0.000} & \nmistat{0.516}{0.000} & \tbd & \nmistatbf{0.662}{0.001} & \tbd & \nmistat{0.181}{0.007} & \tbd  & \\
    & & \tabmethod{DC-DP-Means~\cite{dinari2022revisiting}}
    & \nmistat{0.894}{0.000} & \nmistatbf{0.663}{0.000} & \nmistatbf{0.538}{0.000} & \nmistat{0.516}{0.000} & \nmistat{0.002}{0.000} & \nmistat{0.001}{0.000} & \nmistat{0.000}{0.000} & \nmistat{0.186}{0.000} & \nmistat{0.000}{0.000}  & \\
    \cmidrule(lr){2-13}
    & \multirow{4}{*}{Parallel}
    & \tabmethod{P-DP-Means~\cite{pan2013optimistic}}
    & \nmistat{0.886}{0.000} & \nmistat{0.598}{0.000} & \nmistat{0.166}{0.000} & \nmistat{0.167}{0.000} & \nmistat{0.299}{0.000} & \nmistat{0.180}{0.000} & \nmistat{0.064}{0.000} & \nmistat{0.198}{0.000} & \nmistat{0.539}{0.000}  & \\
    & & \tabmethod{PDC-DP-Means~\cite{dinari2022revisiting}}
    & \nmistat{0.894}{0.000} & \nmistat{0.662}{0.002} & \nmistat{0.534}{0.002} & \nmistat{0.514}{0.004} & \nmistatbf{0.472}{0.002} & \nmistat{0.603}{0.001} & \nmistat{0.438}{0.000} & \nmistat{0.186}{0.000} & \nmistat{0.123}{0.000}  & \\
    & & \tabmethod{DACE~\cite{jiang2017dace}}
    & \nmistat{0.876}{0.000} & \nmistat{0.637}{0.000} & \nmistat{0.505}{0.000} & \nmistat{0.494}{0.000} & \tbd & \nmistat{0.643}{0.000} & \tbd & \nmistat{0.193}{0.000} & \nmistat{0.438}{0.000}  & \\
    & & \tabmethod{DACE\mbox{--}PDC-DP-Means~\cite{jiang2017dace,dinari2022revisiting}}
    & \nmistat{0.878}{0.005} & \nmistat{0.620}{0.002} & \nmistat{0.501}{0.002} & \nmistat{0.482}{0.003} & \nmistat{0.454}{0.001} & \nmistat{0.620}{0.002} & \nmistat{0.454}{0.001} & \nmistat{0.192}{0.001} & \nmistat{0.439}{0.001}  & \\
    \midrule
    \minibatchgrouplabel
    & & \tabmethod{MiniBatch~PDC-DP-Means~\cite{dinari2022revisiting}}
    & \nmistat{0.888}{0.000} & \nmistat{0.622}{0.000} & \nmistat{0.513}{0.000} & \nmistat{0.512}{0.000} & \nmistatgray{0.453}{0.000} & \nmistat{0.605}{0.000} & \nmistatgray{0.518}{0.000} & \nmistat{0.190}{0.000} & \nmistat{0.471}{0.000}  & \\
    & & \tabmethod{\textsc{Online}~\cite{macqueen1967some,kulis2012revisiting,dinari2022revisiting}}
    & \nmistatbfgray{0.898}{0.000} & \nmistatgray{0.634}{0.003} & \nmistatgray{0.516}{0.006} & \nmistatgray{0.514}{0.000} & \nmistat{0.448}{0.001} & \nmistatgray{0.612}{0.000} & \nmistat{0.507}{0.000} & \nmistatbfgray{0.224}{0.000} & \nmistatbfgray{0.600}{0.000}  & \\
    & & \tabmethod{GEMM-EPOC (ours)}
    & \nmistatbfgray{0.898}{0.000} & \nmistatgray{0.634}{0.003} & \nmistatgray{0.516}{0.006} & \nmistatgray{0.514}{0.000} & \nmistat{0.448}{0.001} & \nmistatgray{0.612}{0.000} & \nmistat{0.507}{0.000} & \nmistatbfgray{0.224}{0.000} & \nmistatbfgray{0.600}{0.000}  & \\
    \bottomrule[2pt]
  \end{tabular*}
  \normalsize
\end{table*}

\begin{corollary}[Drift bound and creation pruning under GEMM
  rounding]
\label{cor:gemm-creation}
Suppose every snapshot distance is computed with absolute error at
most $\eta$ (Lemma~\ref{lem:gemm}).  Write $\tilde d_i^0$ for the
computed nearest snapshot distances and
$\tilde D_0 := \max_i \tilde d_i^0$.  Assume $L < 1$ and set
$\Delta' := \frac{(\tilde D_0 + \eta)\, L}{1 - L} .$
Then we have
\begin{enumerate}
\item (Validity.)  $\Delta'$ is an a priori valid uniform drift bound
  in the sense of Corollary~\ref{cor:pruning}.
\item (Skip.)  If $K = K_{\max}$, or
  $(\tilde D_0 + \eta + \Delta')^2 \le \lambda$, no centroid is
  created and the creation scan can be skipped.
\item (Candidate set.)  Every maximizer of $d^{f}$ lies in
  $C' := \{\, i : \tilde d_i^0 \ge \tilde D_0 - 2\Delta' - 2\eta
  \,\}$.  Recomputing exact per-pair distances to the post-update
  codebook only over $C'$ returns the same worst point, worst
  distance, and creation decision as the full scan.
\end{enumerate}
\end{corollary}

Verify--repair makes every committed label exact with respect to the
reconstructed prefix states used at verification, so uncertified GEMM
guesses do not survive
(Appendix~\ref{app:proof-gemm-creation}).
GEMM-EPOC is not bit-identical to
\textsc{Online}.  GEMM distances and closed-form commits use a different
floating-point sequence.  Centroid gaps
$\|\Delta\mu\|_\infty$ (Section~\ref{sec:quality-runtime})
are evidence of agreement with a small gap, not a
bit-exact guarantee.
Lemma~\ref{lem:gemm} gives $\eta\sim\sqrt{d\varepsilon}M$; certificate
inflation is a conservative heuristic relative to
$2\Delta$.

Each method performs $O(bKd)$ distance arithmetic, but their parallel
times differ (Table~\ref{tab:complexity}).  \textsc{Online} has a
$\Theta(bKd)$ dependency chain.  Frozen MiniBatch uses $O(bKd/p)$ but
changes labels.  EPOC adds at most $R\le b$ verification rounds, each
$O(|U|Kd/p)$ and at worst $O(bKd/p)$, for
$O(bKd/p+R\,bKd/p)$.  Empirically $R=0$ for $d\ge16$
on synthetic Gaussian data
(Section~\ref{sec:quality-runtime}), so the cost matches a
parallel pass $O(bKd/p)$ in that regime. This is an empirical statement,
not an expectation over a formal probability model.
GEMM-EPOC uses one matrix-multiply speculation pass and an $O(Kd)$
sufficient-statistic commit.  EPOC uses scalar speculation and replay
to retain bit-identity under Proposition~\ref{prop:bitexact}'s
configuration.

\section{Experiments}
\label{sec:experiments}

We organize the evaluation around three research questions.
\textbf{(Q1)}~How does single-pass EPOC clustering quality compare
with strong multi-pass and mini-batch baselines?
\textbf{(Q2)}~Do EPOC and GEMM-EPOC reproduce the sequential
\textsc{Online} trajectory under identical batches and order?
\textbf{(Q3)}~How does runtime scale with feature
dimension~$d$ and dataset size~$N$ relative to \textsc{Online}?

All single-pass variants share identical
initialization, seed, batches, and batch order, so any quality
difference traces to the labeling mechanism alone. Following
prior work~\cite{dinari2022revisiting}, we hold out 8\% for
test and 2\% of the remainder for validation
($\approx$90.2\%/1.8\%/8\% train/ validation/ test).  Only training points enter
the batch sequence. Per method, we tune $\lambda$, batch size, and
$K_{\max}$ on validation with Optuna~\cite{akiba2019optuna}
(Tree-structured Parzen Estimator~\cite{bergstra2011tpe}, then Covariance Matrix Adaptation
Evolution Strategy~\cite{hansen2001cma} $\lambda$
refine) and rerun the best configuration over ten random states.
The cap is reached on four of nine datasets;
Section~\ref{sec:quality-runtime} tests larger caps.  We report test
Normalized Mutual Information (NMI)
(mean${}\pm{}$std).  Runtime is fit time over 50
repeats. Each method is subject to a per-method time limit.
Configurations that do not finish ten test reruns within the limit are
omitted from Table~\ref{tab:baselines}.
Code and experimental logs are available at
\href{https://\epocrepo}{\textcolor{ACMDarkBlue}{\epocrepotext}}.

Experiments run on a dual-socket Xeon Platinum~8480C
(112~logical CPUs, 128~GB RAM).
Software stack: Linux~5.15, Python~3.12.12, NumPy~1.26.4, OpenBLAS,
and OpenMP, without NUMA binding or CPU pinning.
Quality evaluation sets \texttt{OPENBLAS\_NUM\_THREADS{=}1},
\texttt{MKL\_NUM\_THREADS{=}1}, and
\texttt{OMP\_NUM\_THREADS}${}\le\min(\mathrm{ncpu},16)$.
Runtime benchmarks use all logical CPUs.
We evaluate on
2D Gaussian ($N{=}10^{6}$, mixture of 50 Gaussians),
10D Gaussian ($N{=}10^{5}$, mixture of 20 Gaussians),
MNIST and Fashion-MNIST (PCA-16),
and ImageNet100 and ImageNet1K
(SwAV~\cite{caron2020} features, PCA-64 and PCA-128 respectively),
following~\cite{dinari2022revisiting,xiao2017},
INFMNIST (784-dimensional pixels)~\cite{newling2016nested};
CoverType~\cite{blackard1999,dinari2022sampling};
and KDDCup99 (10\% subset)~\cite{tavalleee2009}.
\textbf{Multi-pass} baselines run until convergence (full-data
Lloyd-style DP/$K$-Means variants, or MiniBatch~$K$-Means with a tuned
$\mathtt{max\_iter}$).
\textbf{Mini-batch} baselines update from batches with delayed creation
(at most one new centroid per batch).
Table~\ref{tab:baselines} lists all methods.
EPOC matches \textsc{Online} by construction, so the table reports
GEMM-EPOC, whose assignments differ only by GEMM rounding
(Section~\ref{sec:method-gemm}).

\subsection{Clustering quality, fidelity, and scaling}
\label{sec:quality-runtime}

To answer~\textbf{(Q1)}, Table~\ref{tab:baselines} evaluates the
\textsc{Online} reference composition and its GEMM-EPOC reproduction
against the baselines using test NMI.
\textsc{Online}/EPOC/GEMM-EPOC achieve the best NMI on 2D Gaussian, KDDCup99, and
CoverType, underperform the strongest completed multi-pass results on
ImageNet100/1K (single-pass cost of the \textsc{Online} trajectory),
and remain competitive on INFMNIST where
serial delayed creation degrades (all points assigned to few
clusters)~\cite{dinari2022revisiting}.
The collapsed DC-DP-Means runs on INFMNIST, ImageNet100, ImageNet1K,
and KDDCup99 terminate at \(K=2\) in the experimental logs.
Within the mini-batch block, \textsc{Online}/EPOC/GEMM-EPOC match or
exceed MiniBatch PDC-DP-Means on seven of nine datasets.
GEMM-EPOC and \textsc{Online} match on all nine, so GEMM rounding does
not change clustering quality.

The theorems hold in exact arithmetic, so~\textbf{(Q2)} tests the code and
the build conditions of Section~\ref{sec:method-drift}, which no proof can
enforce.  To answer~\textbf{(Q2)}, we compare per-batch labels~$z_i$,
centroids~$\mu_k$, counts~$n_k$, and~$K$ under identical initialization.
EPOC matches \textsc{Online}
in every batch, across all batch counts:
\(1112\) batches (\(N{=}10^{4}\)), \(1031\) (\(N{=}10^{5}\)), and
\(1025\) (\(N{=}10^{6}\)), with \(\max\|\Delta\mu\|_\infty = 0\)
throughout, confirming replay-exact equivalence under the controlled
configuration
(Theorem~\ref{thm:endtoend}, Proposition~\ref{prop:bitexact}).
For GEMM-EPOC, \(\max\|\Delta\mu\|_\infty\) stays between
\(2.3{\times}10^{-13}\) and \(8.8{\times}10^{-12}\), while the GEMM
bound~\(\eta\) (Lemma~\ref{lem:gemm}) ranges from
\(1.2{\times}10^{-5}\) to \(4.4{\times}10^{-3}\). Observed drift is
therefore 7--10 orders of magnitude smaller through \(d{=}2048\).
The drift certificate (Section~\ref{sec:method-drift}) skips only
theorem-certified points. When no valid certificate is available, full
verification preserves exactness
(Theorems~\ref{thm:batch} and~\ref{thm:endtoend}).

\begin{figure}[t]
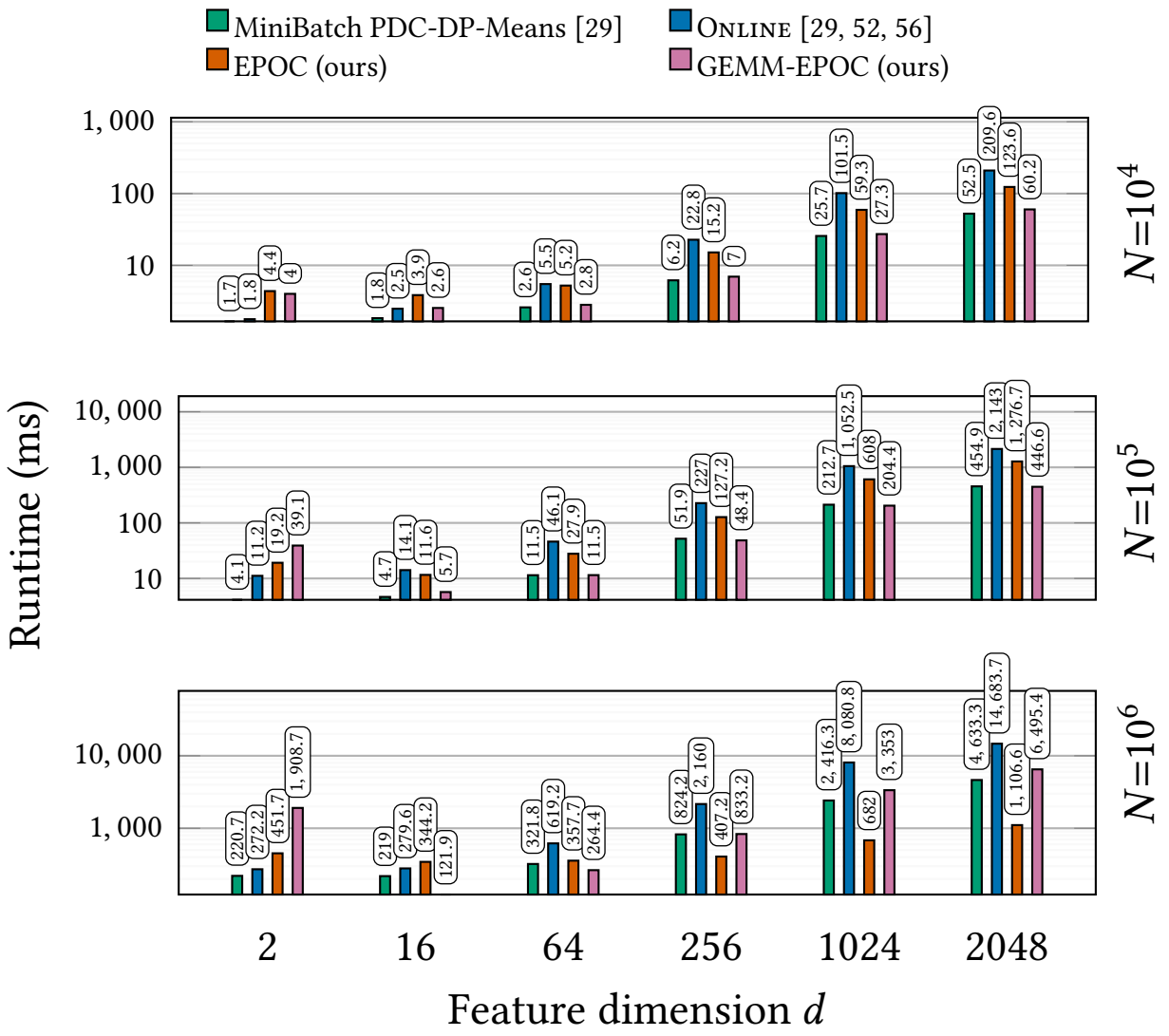

  \centering
  \setlength{\tabcolsep}{2pt}%
  \makebox[\linewidth][c]{%
  \begin{minipage}[c]{1.4em}
    \centering\rtylabel
  \end{minipage}%
  \begin{minipage}[c]{\dimexpr\linewidth-1.6em\relax}
  \begin{tabular}{@{}c c@{}}
    \rtlegend & \\[0.15cm]
    \rtchart%
      {(2,1.66)[1.66] (16,1.84)[1.84] (64,2.60)[2.60] (256,6.19)[6.19] (1024,25.67)[25.67] (2048,52.52)[52.52]}%
      {(2,1.78)[1.78] (16,2.49)[2.49] (64,5.49)[5.49] (256,22.75)[22.75] (1024,101.47)[101.47] (2048,209.56)[209.56]}%
      {(2,4.38)[4.38] (16,3.85)[3.85] (64,5.23)[5.23] (256,15.15)[15.15] (1024,59.32)[59.32] (2048,123.64)[123.64]}%
      {(2,4.01)[4.01] (16,2.55)[2.55] (64,2.82)[2.82] (256,6.96)[6.96] (1024,27.27)[27.27] (2048,60.16)[60.16]} &
    \rtN{4} \\[0.15cm]
    \rtchart%
      {(2,4.13)[4.13] (16,4.65)[4.65] (64,11.45)[11.45] (256,51.90)[51.90] (1024,212.72)[212.72] (2048,454.85)[454.85]}%
      {(2,11.16)[11.16] (16,14.14)[14.14] (64,46.08)[46.08] (256,226.98)[226.98] (1024,1052.49)[1052.49] (2048,2142.95)[2142.95]}%
      {(2,19.16)[19.16] (16,11.60)[11.60] (64,27.87)[27.87] (256,127.18)[127.18] (1024,608.02)[608.02] (2048,1276.67)[1276.67]}%
      {(2,39.10)[39.10] (16,5.69)[5.69] (64,11.49)[11.49] (256,48.43)[48.43] (1024,204.39)[204.39] (2048,446.56)[446.56]} &
    \rtN{5} \\[0.15cm]
    \rtchartbottom%
      {(2,220.65)[220.65] (16,218.96)[218.96] (64,321.84)[321.84] (256,824.22)[824.22] (1024,2416.28)[2416.28] (2048,4633.28)[4633.28]}%
      {(2,272.20)[272.20] (16,279.61)[279.61] (64,619.20)[619.20] (256,2160.04)[2160.04] (1024,8080.84)[8080.84] (2048,14683.67)[14683.67]}%
      {(2,451.68)[451.68] (16,344.19)[344.19] (64,357.66)[357.66] (256,407.16)[407.16] (1024,681.98)[681.98] (2048,1106.60)[1106.60]}%
      {(2,1908.66)[1908.66] (16,121.94)[121.94] (64,264.41)[264.41] (256,833.18)[833.18] (1024,3353.01)[3353.01] (2048,6495.44)[6495.44]} &
    \raisebox{0.5cm}{\rtN{6}} \\
  \end{tabular}%
  \end{minipage}%
  }%
  \caption{Means over 50 fit runtimes in milliseconds (log-scaled vertical axis) versus
    feature dimension on synthetic Gaussian mixtures.  Rows correspond to
    $N{=}10^{4}$, $10^{5}$, and $10^{6}$.  MiniBatch PDC-DP-Means is shown
    only for completeness; the focus is \textsc{Online}, EPOC,
    and GEMM-EPOC.
    }
  \Description{Three stacked bar charts of runtime in milliseconds
    versus feature dimension for dataset sizes
    $N=10^{4}$, $10^{5}$, and $10^{6}$, comparing MiniBatch PDC-DP-Means,
    Online, EPOC, and GEMM-EPOC.}
  \label{fig:runtime-speedup}
\end{figure}

To answer~\textbf{(Q3)}, Figure~\ref{fig:runtime-speedup} reports
50-repeat runtime for
$d \in \{2,16,64,256,1024,2048\}$ and
$N \in \{10^{4},10^{5},10^{6}\}$ under the same $\lambda$, batch size, and
hardware.  Repair rounds are bounded by~$b$ (Theorem~\ref{thm:batch}).
At \(d{=}2\), both EPOC variants are slower than \textsc{Online},
running at \(0.14{\times}\)--\(0.44{\times}\) (GEMM-EPOC) and
\(0.41{\times}\)--\(0.60{\times}\) (EPOC) of \textsc{Online}'s speed.
GEMM setup overhead and auxiliary work dominate the distance
work at this low-\(d\) boundary.
GEMM-EPOC is near break-even at \(d{=}16\); EPOC pulls ahead for
\(d \ge 64\), where both variants outperform \textsc{Online}.
Averaged over this intended regime (\(d\ge 64\)) and all three dataset
sizes, EPOC and GEMM-EPOC achieve \(3.7{\times}\) and \(3.4{\times}\)
end-to-end speedup relative to \textsc{Online}.
At \(N=10^4,10^5,10^6\), EPOC achieves \(1.5{\times}, 1.7{\times}, 8.0{\times}\)
and GEMM-EPOC achieves \(3.1{\times}, 4.7{\times}, 2.4{\times}\).
At \(N{=}10^{6}\), certified EPOC prunes \({\sim}99\%\) of verification
(Corollary~\ref{cor:pruning}) and finishes in 407 to 1107\,ms for
\(d\ge256\), whereas GEMM-EPOC remains memory-bandwidth-bound on the
GEMM pass, reaching 6495\,ms at \(d{=}2048\)
(Figure~\ref{fig:runtime-speedup}).
On the nine evaluation datasets the same pattern holds. End-to-end gains
appear only when the workload is large enough for parallel work to dominate
fixed overhead.  Per dataset, EPOC is faster than \textsc{Online} on six
of nine datasets and at most 7\,ms slower on the other three (2D
Gaussian, MNIST, and Fashion-MNIST), whose fits take at most 111\,ms
(Table~\ref{tab:norepair-baseline}).
With \(\texttt{OMP\_NUM\_THREADS}{=}16\), EPOC reaches \(2.7{\times}\) and
\(3.6{\times}\) over \textsc{Online} on INFMNIST and ImageNet1K,
respectively.
We isolate verify/repair cost with a matched parallel frozen-snapshot
baseline that uses the same Round~0 assignment without verification or
repair, denoted NoRepair
(Appendix~\ref{app:norepair-baseline}).
When repairs do not occur, EPOC is at most $7\%$ slower than NoRepair
at $d\in\{16,64,256\}$.
When repairs occur (nine evaluation datasets, mean $2.58$ repairs per batch),
omitting verify/repair reduces average runtime to $49\%$ of EPOC, but
then only $35\%$ of training labels match \textsc{Online} and the max
NMI drop is $0.319$
(Table~\ref{tab:norepair-baseline}).
NMI and trajectory fidelity measure distinct properties, so NMI
is not monotone with label agreement.  On INFMNIST and
ImageNet1K, NoRepair exceeds \textsc{Online} by ${\approx}0.003$ NMI
($0.451{\pm}0.002$ vs.\ $0.448{\pm}0.001$,
$0.510{\pm}0.000$ vs.\ $0.507{\pm}0.000$) while train-label agreement
falls to $0.099$ and $0.154$.

On the synthetic Gaussian mixtures with \(d \ge 16\),
Proposition~\ref{prop:apriori}'s
\(L=\ln(1+b/\min_k n_k^0)\) satisfies \(L<1\) on at least 98\% of
batches (mean certified fraction \(\approx0.99\)), with no repairs.
At \(d{=}2\), only
54\%--82\% of batches satisfy \(L<1\). Maximum repairs are 1--2 for
\(N\le10^5\) and 34 for \(N{=}10^6\), still below worst-case~\(b\)
(Theorem~\ref{thm:batch}).
An adversarial construction (two interleaved clusters with matched
counts, so centroids cross the decision boundary) forces \(R>0\)
at any dimension, confirming the \(\Theta(b)\) bound.

Sensitivity runs use ten random states and a fixed~$\lambda$.  Raising $K_{\max}$ to twice or four times the tuned cap
gives $K=96.6$ on 10D Gaussian (cap~64) and $K=706$ on INFMNIST
(cap~512), with NMI within $0.002$.  Halving or doubling the batch size
changes the repairs per batch on MNIST ($2.9$, $8.7$, $26.1$ at $b/2$,
$b$, $2b$) and, through batch-dependent creation, the learned $K$ and NMI
on KDDCup99 ($K=256$, $219$, $110$; NMI $0.478$, $0.600$, $0.169$) for
both EPOC and \textsc{Online}.  Shared-node speedups stay above
$1{\times}$ except for 2D Gaussian at $b/2$ ($0.86{\times}$), MNIST at
$2b$ ($0.53{\times}$), and 10D Gaussian at $2b$ ($0.99{\times}$).  In all
these runs EPOC matches \textsc{Online} byte for byte.  On all datasets
but ImageNet1K (not measured), the certificate covers less than $1\%$ of points, all in the first batch.

\section{Discussion}
\label{sec:discussion}

EPOC separates labeling from updating in ordered clustering.  Centroid
updates reduce to sufficient statistics once labels are fixed,
whereas label selection carries the sequential dependency.  Speculate-verify-repair
preserves the
\textsc{Online}~\cite{macqueen1967some,kulis2012revisiting,dinari2022revisiting}
trajectory and accelerates moderate- and high-dimensional workloads.

Online order can be a quality risk under irrevocable
assignments~\cite{bhattacharjee2021no,moshkovitz2021unexpected}. EPOC takes a
specified order as canonical and reproduces it.  This
speculate-verify-repair pattern applies broadly when discrete choices
depend on evolving state while the updates reduce to sufficient
statistics.

With a valid conservative bound, the drift certificate affects
efficiency, not correctness
(Theorems~\ref{thm:batch}--\ref{thm:endtoend}).  When certificates hold,
exactness costs at most $7\%$ relative to frozen-snapshot assignment
without verification.  Omitting verify/repair abandons the
\textsc{Online} trajectory.  Only $35\%$ of training labels match and NMI
can drop by up to $0.319$
(Section~\ref{sec:quality-runtime}, Appendix~\ref{app:norepair-baseline}).
In the worst case EPOC is no faster than \textsc{Online}: adversarial
batches force $\Theta(b)$ repairs (Section~\ref{sec:method-drift}), so
the certificate gives average-case pruning, not a worst-case speedup.
Pruning also needs $L < 1$ (Proposition~\ref{prop:apriori}), which
fails after the first batch on the evaluation datasets
(Section~\ref{sec:quality-runtime}); their speedups come from
parallel distance work alone.  EPOC delivers exact trajectory preservation under parallelism
at verify/repair cost in the intended regime.  EPOC also assumes
delayed creation.  Standard DP-Means opens centroids inline,
changing the centroid set within a batch.  A creation could be verified
like a label and the suffix re-speculated against the new centroid, as
in OIR~\cite{straub2015small}, but Lemma~\ref{lem:prefix-exact} assumes a
fixed centroid set and a young centroid voids the drift bound, so
batches with many creations would approach sequential cost.  We leave
this to future work.

End-to-end speedups over
\textsc{Online} therefore concentrate on large-$N$, moderate-to-high-dimensional
regimes ($d\ge 64$).
Smaller or low-$d$ quality benchmarks need not exhibit the same gains,
as fixed parallel cost and weak certificates dominate distance work there.
The present evaluation is CPU-only.
A GPU BLAS backend for GEMM-EPOC remains future work for the
memory-bandwidth-bound regime at large~$d$.


\bibliographystyle{ACM-Reference-Format}
\bibliography{shared/references}

\appendix

\section{Proofs}
\label{sec:proofs}

Standalone executable scripts that check each lemma, proposition, and
theorem in this appendix are at\\
\href{https://\epocrepo/proofs}{\textcolor{ACMDarkBlue}{\underline{\epocrepo/proofs}}}.

\subsection{Proof of Lemma~\ref{lem:order}}
\label{app:proof-order}
\begin{proof}
Induct on $i$.  The case $i=0$ is immediate.  Assume
\begin{equation*}
  \mu_k^{(i-1)}
  = \frac{n_k^0\, \mu_k^0 + \sum_{t=1}^{i-1} x_{j_t}}{n_k^0 + (i-1)} .
\end{equation*}
Equation~\eqref{eq:recursion} then gives
\begin{align*}
  \mu_k^{(i)}
  &= \Bigl(1 - \tfrac{1}{n_k^0 + i}\Bigr)\mu_k^{(i-1)}
     + \tfrac{1}{n_k^0 + i}\, x_{j_i} \\
  &= \frac{(n_k^0 + i - 1)\,\mu_k^{(i-1)} + x_{j_i}}{n_k^0 + i}
   = \frac{n_k^0\, \mu_k^0 + \sum_{t=1}^{i} x_{j_t}}{n_k^0 + i} .
\end{align*}
At $i=m$ this expression is symmetric in the assigned points
(\citet[\S2.1]{macqueen1967some};
\citet[\S3.1, Eq.~(5) and \S3.3]{bottou1994convergence}).
\end{proof}

\subsection{Proof of Lemma~\ref{lem:prefix-exact}}
\label{app:proof-prefix-exact}
\begin{proof}
Strong induction on $i$.  The empty prefix is identical.  If labels
before $i<i^\star$ are sequential-exact, Corollary~\ref{cor:prefix}
and Lemma~\ref{lem:order} give identical states at $i-1$.  Hence $z_i^{*} = \arg\min_{k} \|x_i - \mu_k^{(i-1)}\|_2^2$
is the sequential label by Convention~\ref{conv:ties}.  As
$i<i^\star$ is no mismatch, $\hat z_i=z_i^*=z_i^{\mathrm{seq}}$.
Corollary~\ref{cor:prefix} gives identical states at $i$.
\end{proof}

\subsection{Proof of Lemma~\ref{lem:progress}}
\label{app:proof-progress}
\begin{proof}
Lemma~\ref{lem:prefix-exact} makes all earlier labels and the state
used at $i_r^\star$ sequential-exact, so the correction is
$\hat z_{i^{\star}_r} = z_{i^{\star}_r}^{*}
 = z_{i^{\star}_r}^{\mathrm{seq}}$.
Earlier positions remain unchanged.  Reconstruction and verification
therefore pass through $i_r^\star$ next round, implying
$i_{r+1}^\star>i_r^\star$.
\end{proof}

\subsection{Proof of Theorem~\ref{thm:endtoend}}
\label{app:proof-endtoend}
\begin{proof}
Induct over batches.  Identical entering states yield identical labels,
centroids, and counts by Theorem~\ref{thm:batch}.  Delayed creation is
deterministic under Convention~\ref{conv:ties}.  Identical post-update
states yield the same worst point and decision
$\min_k \|x_{j^{\star}} - \mu_k\|_2^2 > \lambda \ \wedge\ K < K_{\max}$,
and hence the same new centroid and count.  The initial states match,
completing the induction.
\end{proof}

\subsection{Proof of Proposition~\ref{prop:bitexact}}
\label{app:proof-bitexact}
\begin{proof}
The new step is to match \textsc{Online}'s floating-point operation
sequence.  Counts below $2^{53}$ are exact in double
precision~\cite{goldberg1991,ieee7542019}.  Given correct labels before
$i$, \textsc{Online} applies Equation~\eqref{eq:recursion} to each
centroid's members in batch order.  Interleaved updates to other
centroids do not access its state.  Replay~(i) therefore applies the
identical scalar sequence to identical inputs and produces bit-identical
prefix states.  With those prefixes in hand,
Lemma~\ref{lem:prefix-exact}, Lemma~\ref{lem:progress}, and
Theorem~\ref{thm:batch} lift the argument as in exact arithmetic.
Commit~(ii) and delayed creation replay the same operations.  Batch
induction yields bit-identical trajectories.
\end{proof}

\subsection{Proof of Lemma~\ref{lem:drift}}
\label{app:proof-drift}
\begin{proof}
Let $\nu^{(j)}$ be centroid $k$ after its $j$th assignment.  For the
assigned point $x$, Equation~\eqref{eq:online-update} gives
\begin{equation*}
  \nu^{(j)} - \nu^{(j-1)}
  = \Bigl(1 - \tfrac{1}{n_k^0 + j}\Bigr)\nu^{(j-1)}
    + \tfrac{1}{n_k^0 + j}\,x - \nu^{(j-1)}
  = \frac{x - \nu^{(j-1)}}{n_k^0 + j} ,
\end{equation*}
so $\|\nu^{(j)}-\nu^{(j-1)}\|_2\le D/(n_k^0+j)$.
Every intermediate state is some $\nu^{(j)}$.  Telescoping gives
\begin{align*}
  \bigl\| \nu^{(j)} - \mu_k^0 \bigr\|_2 
  =& \Bigl\| \sum_{l=1}^{j} \bigl(\nu^{(l)} - \nu^{(l-1)}\bigr)
    \Bigr\|_2 \\
  \le & \sum_{l=1}^{j} \bigl\|\nu^{(l)} - \nu^{(l-1)}\bigr\|_2
  \le \sum_{l=1}^{m_k} \frac{D}{n_k^0 + l}
  = \Delta_k .
\end{align*}
Because $1/t$ decreases,
$\frac{1}{n + l} \le \int_{n+l-1}^{n+l} \frac{dt}{t}$ for each $l$,
and summing gives
$\sum_{l=1}^{m} \frac{1}{n+l}
 \le \int_{n}^{n+m} \frac{dt}{t}
 = \ln\frac{n+m}{n}$.
\end{proof}

\subsection{Proof of Proposition~\ref{prop:margin}}
\label{app:proof-margin}
\begin{proof}
At point $i$, each sequential center is within $\Delta_k$ of its
snapshot.  The triangle inequality gives, for $k\ne\hat z_i$,
\begin{align*}
  \|x_i - \mu_k^{\mathrm{seq},(i-1)}\|_2
  &\;\ge\; \|x_i - \mu_k^0\|_2 - \Delta_k \\
  &\;>\; \|x_i - \mu_{\hat z_i}^0\|_2 + \Delta_{\hat z_i}
  \;\ge\; \|x_i - \mu_{\hat z_i}^{\mathrm{seq},(i-1)}\|_2 ,
\end{align*}
by the strict margin hypothesis.  Thus $\hat z_i$ is the unique
sequential minimizer (cf.~\cite[Lemma~5.2 and Prop.~5.3]{sabit2026stability}).
\end{proof}

\subsection{Proof of Proposition~\ref{prop:apriori}}
\label{app:proof-apriori}
\begin{proof}
Let $\Delta_{\max}:=\max_k\Delta_k$ for the path-length bounds of
Lemma~\ref{lem:drift}.  For point $x_i$, its snapshot-nearest
$\hat k:=\hat z_i$ satisfies
$\|x_i - \mu_{\hat k}^0\|_2 = \min_k \|x_i - \mu_k^0\|_2 \le D_0$.
Since $\hat k$ is feasible for the sequential assignment, the triangle
inequality gives
\begin{align*}
  \bigl\| x_i - \mu_{z_i^{\mathrm{seq}}}^{\mathrm{seq},(i-1)}
  \bigr\|_2
  &\;\le\;
  \bigl\| x_i - \mu_{\hat k}^{\mathrm{seq},(i-1)} \bigr\|_2\\
  &\;\le\;
  \|x_i - \mu_{\hat k}^0\|_2
  + \bigl\| \mu_{\hat k}^{\mathrm{seq},(i-1)} - \mu_{\hat k}^0
    \bigr\|_2
  \;\le\; D_0 + \Delta_{\max} .
\end{align*}
Thus $D\le D_0+\Delta_{\max}$.  Lemma~\ref{lem:drift}, $m_k\le b$,
and monotonicity yield
\begin{equation*}
  \Delta_{\max}
  \;\le\; D \max_k \ln\!\Bigl(1 + \frac{m_k}{n_k^0}\Bigr)
  \;\le\; D\, L
  \;\le\; (D_0 + \Delta_{\max})\, L .
\end{equation*}
Since $\Delta_{\max}<\infty$ and $L<1$, rearrangement gives
$\Delta_{\max}\le D_0L/(1-L)$, which bounds every intermediate
displacement by Lemma~\ref{lem:drift}.
\end{proof}

\subsection{Proof of Corollary~\ref{cor:pruning}}
\label{app:proof-pruning}
\begin{proof}
(1) Proposition~\ref{prop:margin} with $\Delta_k\equiv\Delta$ makes
every certified speculated label sequential-exact.  The pruned loop
never modifies it.

(2) Let $i_U^\star$ be the earliest uncertified mismatch.  Strong
induction gives exact labels before it.  Certified positions use
part~(1).  At an uncertified position, exact earlier labels imply exact
prefix states by Lemma~\ref{lem:order} and
Corollary~\ref{cor:prefix}, so verification returns the sequential
label.  Lemma~\ref{lem:progress} therefore applies to uncertified
positions, giving at most $|U|$ repairs.  At termination all labels are
exact, and Theorem~\ref{thm:batch} gives the final state.
\end{proof}

\subsection{Proof of Lemma~\ref{lem:nearest-stability}}
\label{app:proof-nearest-stability}
\begin{proof}
Because final positions are intermediate sequential positions,
$\|\mu_k^{\mathrm{final}}-\mu_k^0\|_2\le\Delta$.  Fix $i$ and write
$a_k := \|x_i - \mu_k^{\mathrm{final}}\|_2$ and
$c_k := \|x_i - \mu_k^0\|_2$.  The reverse triangle inequality gives
\begin{equation*}
  |a_k - c_k|
  \;\le\; \|\mu_k^{\mathrm{final}} - \mu_k^0\|_2
  \;\le\; \Delta .
\end{equation*}
Let
$k^{*}$ attain $\min_k c_k = d_i^0$.  Then
$d_i^{f} = \min_k a_k \le a_{k^{*}} \le c_{k^{*}} + \Delta
 = d_i^0 + \Delta$.
Symmetrically, with $k^{\dagger}$ attaining $\min_k a_k = d_i^{f}$,
$d_i^0 = \min_k c_k \le c_{k^{\dagger}} \le a_{k^{\dagger}} + \Delta
 = d_i^{f} + \Delta$.
Combining yields the claim (cf.~\cite[Lemma~2]{elkan2003using}).
\end{proof}

\subsection{Proof of Lemma~\ref{lem:gemm}}
\label{app:proof-gemm}
\begin{proof}
Under the standard model~\cite{higham2002}
$\mathrm{fl}(a \circ b) = (a \circ b)(1 + \delta)$ with
$|\delta| \le \varepsilon$, a length-$d$ inner product satisfies
\begin{equation*}
  \bigl| \mathrm{fl}(u^{\top} v) - u^{\top} v \bigr|
  \;\le\; \gamma_d \sum_{j=1}^{d} |u_j|\,|v_j|,
  \qquad
  \gamma_d := \frac{d\varepsilon}{1 - d\varepsilon} \,;
\end{equation*}
including blocked or FMA GEMM schedules~\cite[Thm.~3.1 and
\S3.5]{higham2002}.  Apply it to the three inner products in
$\|x\|_2^2 - 2\,x^{\top}\mu + \|\mu\|_2^2$ and bound their absolute
sums by Cauchy--Schwarz:
\begin{align*}
  \sum_j x_j^2 &= \|x\|_2^2 \le M^2,
  \\
  \sum_j |x_j|\,|\mu_j| &\le \|x\|_2 \|\mu\|_2 \le M^2,
  \\
  \sum_j \mu_j^2 &= \|\mu\|_2^2 \le M^2 .
\end{align*}
Their combined inner-product error is at most
$\gamma_d (\|x\|_2^2 + 2\|x\|_2\|\mu\|_2 + \|\mu\|_2^2)
 = \gamma_d (\|x\|_2 + \|\mu\|_2)^2 \le 4\gamma_d M^2$.
The two additions each contribute at most $\varepsilon$ times their
intermediate sum.  Bounding
$\mathrm{fl}(\|x\|_2^2 - 2x^{\top}\mu) + \mathrm{fl}(\|\mu\|_2^2)$
by $4M^2$ yields the combined addition error $\le 8\varepsilon M^2$
\cite[Lemma~3.1]{higham2002}.  Thus, for
$d\varepsilon \le \tfrac12$,
\begin{equation*}
  \bigl| \mathrm{fl}(s_{ik}) - s_{ik} \bigr|
  \;\le\; \bigl(4\gamma_d + 8\varepsilon\bigr) M^2
    + O(\varepsilon^2)
  \;\le\; C_g\, d\, \varepsilon\, M^2 =: \eta^2
\end{equation*}
The implemented constant $\eta^2 = 8(d+4)\,\varepsilon\,M^2$ dominates this
bound and also covers square-root rounding and clamping.  Clamping,
$\tilde s_{ik} = \max(\mathrm{fl}(s_{ik}), 0)$, can only decrease the
error.  If $\mathrm{fl}(s_{ik}) < 0$ then, since the exact value
$s_{ik} \ge 0$,
$|\tilde s_{ik} - s_{ik}| = s_{ik} \le
 |\mathrm{fl}(s_{ik}) - s_{ik}|$.

For $a,c\ge0$,
$(\sqrt{a} - \sqrt{c}\,)^2
 \le (\sqrt{a} - \sqrt{c}\,)(\sqrt{a} + \sqrt{c}\,)
 = a - c$,
so $|\sqrt a-\sqrt c|\le\sqrt{|a-c|}$.  With
$a=\tilde s_{ik}$ and $c=d_{ik}^2$,
$|\tilde d_{ik} - d_{ik}|
 = |\sqrt{\tilde s_{ik}} - \sqrt{s_{ik}}\,|
 \le \sqrt{\eta^2} = \eta$
with final square-root rounding absorbed into $C_g$.
\end{proof}

\subsection{Proof of Corollary~\ref{cor:gemm-creation}}
\label{app:proof-gemm-creation}
\begin{proof}
(1) Since $d_i^0 \le \tilde d_i^0 + \eta$, the exact
maximum satisfies $D_0 \le \tilde D_0 + \eta$.  The proof of
Proposition~\ref{prop:apriori} bounds every intermediate displacement
by $D_0 L/(1-L)$, monotone in $D_0$.  Substitution gives $\Delta'$.

(2) Lemma~\ref{lem:nearest-stability} with
$\Delta'$,
$d_i^{f} \le d_i^0 + \Delta' \le (\tilde D_0 + \eta) + \Delta'$ for
all $i$, so
$\max_i (d_i^{f})^2 \le (\tilde D_0 + \eta + \Delta')^2 \le \lambda$
and the creation test fails.  The $K$-cap case is immediate.

(3) If $i$ maximizes $d^{f}$,
Corollary~\ref{cor:creation-pruning}(2) applied with the valid bound
$\Delta'$ and the exact quantities,
$d_i^0 \ge D_0 - 2\Delta'$.  From
$\tilde d_i^0 \le d_i^0 + \eta$ for all $i$ we get
$\tilde D_0 \le D_0 + \eta$, i.e.\ $D_0 \ge \tilde D_0 - \eta$.
Combining,
\begin{equation*}
  \tilde d_i^0 \;\ge\; d_i^0 - \eta
  \;\ge\; D_0 - 2\Delta' - \eta
  \;\ge\; \tilde D_0 - 2\Delta' - 2\eta ,
\end{equation*}
so $i\in C'$.  Exact rescanning of this superset preserves the full
scan's argmax, maximum, and decision.
\end{proof}

\section{Additional Results}
\label{app:results}
\label{app:norepair-baseline}

Table~\ref{tab:norepair-baseline} gives the per-dataset runtimes and the
NoRepair ablation.  EPOC's NMI equals that of \textsc{Online} on all nine
datasets (Theorem~\ref{thm:endtoend}), whereas NoRepair's NMI is lower on
six and higher on three.  The repair count does not predict agreement:
on 2D Gaussian EPOC repairs $0.29$ labels per batch, yet NoRepair matches
only $11\%$ of \textsc{Online}'s training labels; on CoverType, with
$0.17$ repairs per batch, it matches $73\%$.
With $p{=}1$ to $10$ threads at $N{=}10^{6}$, $d{=}256$, EPOC drops from 1322 to 213\,ms ($6.2{\times}$), NoRepair from 1309 to 195\,ms ($6.7{\times}$), and \textsc{Online} only from 2144 to 1290\,ms.

\begin{table}[t]
\centering
\caption{NoRepair frozen-snapshot ablation vs.\ \textsc{Online} and EPOC
  at validation-tuned $\lambda$/batch/$K_{\max}$ (ten random states,
  Xeon Platinum~8480C, \texttt{OMP\_NUM\_THREADS}${=}16$).
  Agree: fraction of training labels matching \textsc{Online}.
  $R$: mean EPOC repairs per batch.}
\label{tab:norepair-baseline}
\small
\resizebox{\columnwidth}{!}{%
\begin{tabular}{@{}lrrrrrrrr@{}}
\toprule[2pt]
& \multicolumn{3}{c}{NMI} & \multicolumn{3}{c}{time (ms)} & Agree & $R$ \\
\cmidrule(lr){2-4}\cmidrule(lr){5-7}\cmidrule(lr){8-8}\cmidrule(l){9-9}
Dataset
  & \textsc{Online} & EPOC & NoRepair
  & \textsc{Online} & EPOC & NoRepair
  & NoRepair & \\
\midrule[1pt]
2D Gaussian   & 0.898 & 0.898 & 0.890 & 104 & 111 & 85 & 0.113 & 0.29 \\
10D Gaussian  & 0.634 & 0.634 & 0.641 & 29 & 22 & 10 & 0.264 & 3.51 \\
MNIST         & 0.516 & 0.516 & 0.511 & 25 & 26 & 9 & 0.165 & 8.69 \\
Fashion-MNIST & 0.514 & 0.514 & 0.495 & 10 & 11 & 5 & 0.199 & 3.38 \\
INFMNIST      & 0.448 & 0.448 & 0.451 & 51187 & 18915 & 6368 & 0.099 & 2.24 \\
ImageNet100   & 0.612 & 0.612 & 0.609 & 381 & 217 & 81 & 0.608 & 3.10 \\
ImageNet1K    & 0.507 & 0.507 & 0.510 & 27250 & 7659 & 3846 & 0.154 & 0.59 \\
CoverType     & 0.224 & 0.224 & 0.195 & 441 & 135 & 79 & 0.725 & 0.17 \\
KDDCup99      & 0.600 & 0.600 & 0.281 & 2619 & 915 & 521 & 0.851 & 1.28 \\
\bottomrule[2pt]
\end{tabular}%
}
\end{table}

\end{document}